%% file: main.tex
\documentclass[10pt,twocolumn,letterpaper]{article}

\usepackage[pagenumbers]{cvpr}

\input{preamble}

\definecolor{cvprblue}{rgb}{0.21,0.49,0.74}
\usepackage[pagebackref,breaklinks,colorlinks,allcolors=cvprblue]{hyperref}

\def\confName{CVPR}
\def\confYear{2027}

\title{\vspace{-12mm}SURGENT: A Benchmark for Tool-Using Agents on Cataract Surgical Videos}
\author{
Tajamul Ashraf$^{1}$ \quad
Tomas A.\ Cort$^{2}$ \quad
Ibrahim Dehshini Ali$^{2}$ \quad
Shameema Sikder$^{2,3}$ \\
S.\ Swaroop Vedula$^{3}$ \quad
Daniel Khashabi$^{1}$ \quad
Vishal M.\ Patel$^{1,4}$ \\[0.6em]
$^{1}$Department of Computer Science, Johns Hopkins University \\
$^{2}$Wilmer Eye Institute, Johns Hopkins University \\
$^{3}$Malone Center for Engineering in Healthcare, Johns Hopkins University \\
$^{4}$Department of Electrical and Computer Engineering, Johns Hopkins University \\[0.6em]
{ Project page: \url{https://tajamul21.github.io/SURGENT/}} \\[0.3em]
}

\begin{document}
\maketitle
\input{sections/abstract}
\input{sections/introduction}
\input{sections/related_work}
\input{sections/benchmark}

\input{sections/results}
\input{sections/conclusion}

\section*{Acknowledgements}
This work was supported by grants from the National Institutes of Health, U.S.A.: NIH 1R01EB038734 and NIH 1R01EY033065. The content is solely the responsibility of the authors and does not necessarily represent the official views of the National Institutes of Health. This study was supported by an unrestricted grant from Research to Prevent Blindness to the Wilmer Eye Institute.

\section*{LLM Usage Statement}
GPT-6 Astra drafted the surgical-technique question--answer pairs and the initial reference trajectories. Clinicians and technical annotators reviewed every draft and corrected, rewrote or discarded it; only verified items are in the benchmark. Gemini~2.5 Flash Lite and Qwen3.5-27B serve as judges for the surgical-reasoning metrics, cross-checked by a clinician. We used Claude to edit the text for clarity and grammar. The authors checked every number, claim, and citation and take full responsibility for the paper.

{
    \small
    \bibliographystyle{ieeenat_fullname}
    \bibliography{main}
}

\clearpage
\appendix
\input{sections/supplementary}

\end{document}

%% file: preamble.tex
\usepackage{pifont,colortbl,makecell}

\definecolor{catA}{HTML}{FDF3D0}     
\definecolor{catB}{HTML}{DDEFE0}     
\definecolor{catC}{HTML}{F7DEDE}     
\definecolor{catD}{HTML}{E6E1F2}     
\definecolor{tabours}{HTML}{D9ECF7}  

\definecolor{okgreen}{HTML}{1F8A70}
\definecolor{nored}{HTML}{D1495B}
\newcommand{\yesmark}{\textcolor{tickgreen}{\ding{51}}}
\newcommand{\nomark}{\textcolor{crossred}{\ding{55}}}

\usepackage{multirow,colortbl,pifont,xspace,makecell}
 
\providecommand{\ours}{\textsc{SURGENT}\xspace}
 
\usepackage{pifont}
\definecolor{tickgreen}{HTML}{2ECC40}
\definecolor{crossred}{HTML}{F0382B}
\usepackage{tcolorbox}
 \definecolor{flagred}{HTML}{C8323F}
\definecolor{fixblue}{HTML}{2B4BB0}

\definecolor{rowclosed}{HTML}{EEF3FB}
\definecolor{rowopen}{HTML}{F4F9F4}
\definecolor{rowbase}{HTML}{F6F6F6}
\usepackage{colortbl}

\usepackage{array}
\definecolor{catA}{HTML}{DDEFE0}   
\definecolor{catB}{HTML}{F7DEDE}   
\definecolor{catC}{HTML}{E6E1F2}   
\definecolor{catD}{HTML}{E3EEFB}   
\definecolor{colall}{HTML}{EFEFEF} 
\definecolor{basegray}{HTML}{8A8A8A}
\definecolor{bestblue}{HTML}{2D2DE0}
\definecolor{catE}{HTML}{FFF0DC}   

\definecolor{CatT}{HTML}{0E7F74}
\definecolor{CatP}{HTML}{9B2335}
\definecolor{CatS}{HTML}{2F4E9E}
\definecolor{CatM}{HTML}{8A6A12}
\definecolor{CatK}{HTML}{6A4FB3}

\usepackage{tabularx}
\usepackage{colortbl}
\definecolor{mhead}{HTML}{2F4858}   
\definecolor{mstep}{HTML}{E3EDF9}   
\definecolor{mstepD}{HTML}{2B5C9E}
\definecolor{me2e}{HTML}{E1F2E8}    
\definecolor{me2eD}{HTML}{1E7A4F}
\definecolor{mrsn}{HTML}{FCE9DA}    
\definecolor{mrsnD}{HTML}{B5541C}
\definecolor{mbeh}{HTML}{F3ECFA}    
\definecolor{mbehD}{HTML}{6A4FB3}
\definecolor{mrow}{HTML}{F8F9FB}    
\newcommand{\mband}[2]{\rowcolor{#1}\multicolumn{3}{@{}c@{}}{\rule{0pt}{2.4ex}\textsc{#2}}\\}
\newcommand{\msym}[2]{\textcolor{#1}{\textbf{#2}}}
\newcolumntype{Y}{>{\raggedright\arraybackslash}X}
\renewcommand{\mband}[2]{\rowcolor{#1}\multicolumn{2}{@{}c@{}}{\rule{0pt}{2.4ex}\textsc{#2}}\\}

%% file: sections/abstract.tex
\begin{abstract}
Surgeons improve by reviewing recorded operations, and the questions they ask there can rarely be answered from a single frame: Did the capsulorhexis stay controlled? When did the complication begin? How long did each step take? Answering them means searching a long procedure for a brief moment, inspecting and measuring what happens there, and judging it against how the operation should unfold. Tool-using agents are built for exactly this kind of active investigation, yet no benchmark tests whether they can carry it out on surgical video. We introduce \ours{}, a benchmark for tool-using agents on surgical video, developed with surgeons and built on cataract surgery, one of the most common operations worldwide. \ours{} contains 1,905 tasks that probe situation awareness, surgical technique, intraoperative events, and temporal reasoning. Every task comes with a clinician-verified, executable trajectory over 20 diverse tools for temporal search, perception, spatial localization, measurement, and knowledge retrieval, totalling 9,198 verified steps. We evaluate agents in three complementary modes: predicting each next step from a verified history, solving each task end to end with live tool outputs, and auditing whether their reasoning is grounded in evidence and consistent with the surgical workflow. Benchmarking 17 general, medical, and proprietary vision-language models, we find that the strongest agents answer fewer than half of the questions (46.0\%) and open-weight agents at most 31.4\%. When given oracle clinician-verified evidence, open-weight agents gain up to 48 points, indicating that finding the evidence, rather than reasoning over it, is the main bottleneck. Code and data are available at \href{https://github.com/Tajamul21/SURGENT}{https://github.com/Tajamul21/SURGENT}
\end{abstract}

%% file: sections/introduction.tex
\section{Why Surgical Tool Agents?}
\label{sec:intro}
 
\begin{figure}[t]
  \centering
    \includegraphics[width=\columnwidth]{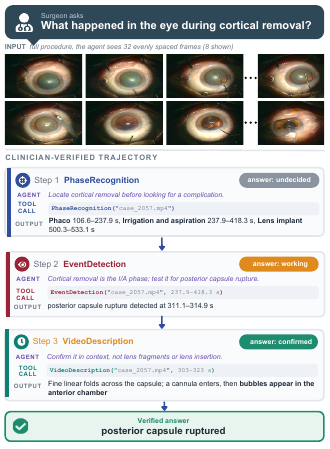}
  \caption{\textbf{A representative example from \ours.} A surgeon asks what happened during cortical removal in a cataract operation. Each step shows the agent's reasoning, the exact tool call and the returned output, and the answer is updated as evidence accumulates. Both the trajectory and the answer are clinician-verified.}
  \label{fig:teaser}
  \vspace{-0.4cm}
\end{figure}

Cataract is the leading cause of blindness worldwide~\cite{steinmetz2021causes}, and surgery is the only treatment. More than 20 million cataract operations are performed each year~\cite{cicinelli2023cataracts},  yet the supply of surgeons grows slowly. Training and improving cataract surgeons relies on reviewing recorded operations: competency is judged step by step, and trainees ask how they did, how to improve, and whether their errors form a trend. Such questions rarely concern a single frame. \emph{Was the capsulorhexis completed without a radial tear? How long did cortical removal take?} Answering them means finding a brief event in a long procedure, inspecting or measuring it, and checking it against the expected surgical workflow, work that today falls to supervising surgeons, whose time is scarce.

This multi-step review is a natural fit for tool-using agents. Rather than answering in one pass, an agent can decide which part of the video to inspect, call tools, and revise its answer as evidence accumulates~\cite{react, GTA, ashraf2025agent}, much as a human does. Such agents could enable interactive video review, automated case reports, and trainee-facing assistants. Agentic benchmarks now cover general multimodal tasks with real tools~\cite{wang2026gta2, gaia, ashraf2025agent} and, more recently, clinical images and records~\cite{jiang2025medagentbench, schmidgall2024agentclinic, ashraf2026medcta}.

However, surgical videos pose a challenge these benchmarks do not address: evidence is temporal and sparse, so an agent is only as good as its ability to find the right window. Surgical benchmarks do not fill this gap either. Existing datasets target recognition of phases, instruments, and anatomy~\cite{schoeffmann2018cataract101, ghamsarian2024cataract1k}, or question answering on short preselected clips~\cite{seenivasan2022surgicalvqa}. Recent agentic surgical benchmarks~\cite{medclaw2026, surgagentgym} show that tool use helps on some tasks, but they evaluate final answers or tool-use statistics rather than verified reasoning trajectories. As \cref{tab:comparison} shows, none combines surgical video, executable tools, and clinician-verified trajectories.

We introduce \ours, a benchmark for tool-using agents, with 1,905 tasks on 537 cataract surgery videos. Its tasks come from four sources that probe different abilities: surgeon-authored situation-awareness questions (593), questions about intraoperative events (344), temporal-reasoning questions (797), and surgical technique questions (171). Agents work with an executable suite of 20 tools for temporal localization, perception, spatial grounding, measurement, and external knowledge. Each task comes with a reference tool trajectory that clinicians verified step by step, 9,198 steps in total.

On top of this data we also build an agentic evaluation harness that targets the failure modes above. In \emph{process-level} mode, the agent predicts each step of the verified trajectory, isolating tool selection and argument prediction from error propagation. In \emph{end-to-end} mode, the agent solves each question with real tool outputs, and we score the final answer and the tools it chose. In \emph{surgical-reasoning} mode, we check each end-to-end trajectory against the verified evidence: whether its claims are grounded in tool outputs, consistent with the surgical workflow, and complete in the clinical factors a surgeon would weigh, and whether the agent abstains or recovers when its tools fail.

We evaluate 17 open, medical, and proprietary VLMs in a common harness. Even the strongest agents answer fewer than half of the questions end-to-end, and nearly three-quarters of open-weight failures happen before any search begins. Given the verified evidence, the same models answer up to 88\% of temporal questions, so the bottleneck is locating a brief moment in a long procedure. Answer accuracy also hides grounding: the two strongest agents tie on accuracy, but on full procedures 50.9\% of one's correct answers are grounded and 1.4\% of the other's.
\noindent Our contributions are:
\begin{itemize}
  \item \textbf{\ours{}}, to our knowledge the first surgical video benchmark that pairs clinician-grounded questions with clinician-verified, executable tool trajectories: 1,905 tasks on 537 cataract videos, with 9,198 verified steps.
  \item \textbf{An executable surgical tool suite and harness} with 20 tools, fixed tool settings, and video-aware argument matching, so that all agents are compared under identical tools and prompts.
  \item \textbf{A three-mode evaluation protocol} that separates process-level tool use, end-to-end task success, and the soundness of surgical reasoning, and uses verified evidence windows to test whether each correct answer is grounded and where each failure begins.
  \item \textbf{A study of 17 VLM agents} showing that they fail at finding evidence rather than reading it (up to 48 points gained from verified evidence), and that only 25.0\% of correct answers are grounded.
\end{itemize}

%% file: sections/related_work.tex
\begin{figure*}[t]
  \centering
  \includegraphics[width=\textwidth]{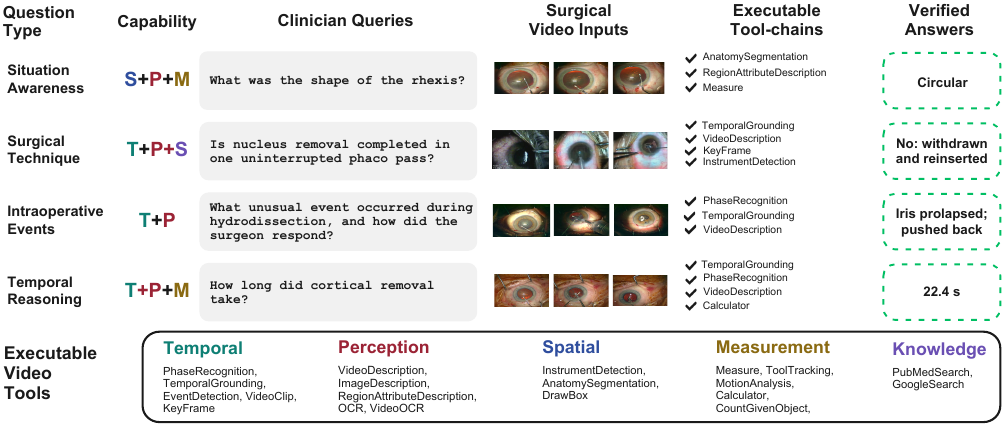}
  \caption{\textbf{Examples from \ours.} Each question comes with a surgical video, a clinician-verified tool-chain, and a verified answer, and requires a different mix of skills. No question names its tools, so the agent must choose among the 20 tools from five categories.}
  \label{fig:examples}
\end{figure*}

\section{Related Work}
\label{sec:related}

\input{tables/comparison}

\noindent\textbf{Tool-using multimodal agents.}
Early multimodal agents used a language model as a controller that reasoned in text and called external vision tools such as detectors, segmenters, and captioners~\cite{hugginggpt, visualgpt, mmreact}, or composed them into executable programs~\cite{gupta2023visprog, suris2023vipergpt}. Vision--language models (VLMs) now take this role directly: they see the images or video themselves and decide which tool to call next. The first agent benchmarks were largely text-based with simulated or API-only tools~\cite{toolbench, apibank}, or multimodal with generated queries~\cite{mnms}. GTA~\cite{GTA} moved evaluation toward real user queries, deployed tools, and image inputs, and introduced step-by-step scoring of instruction following, tool selection, and arguments; GTA-2~\cite{wang2026gta2} extends this to open-ended workflows scored by checkpoints. GAIA~\cite{gaia} stresses multi-step reasoning over documents and images, and Agent-X~\cite{ashraf2025agent} evaluates VLM agents on images and short videos. For long videos, where a fixed budget of sampled frames rarely contains the evidence~\cite{fu2025videomme}, agents search the recording instead of encoding all of it~\cite{wang2024videoagent, videoseek2026, videoresearcher2026}, but they are evaluated on general-domain video and by final answers only. In medicine, tool-using agents have been built for medical images and chest radiographs~\cite{li2024mmedagent, fallahpour2025medrax}, agent benchmarks cover dialogue, health records, and clinical images~\cite{schmidgall2024agentclinic, jiang2025medagentbench}, and MedCTA~\cite{ashraf2026medcta} pairs clinical image tasks with clinician-verified tool trajectories. None of these cover long procedural video. \ours brings trajectory-level evaluation of VLM agents to surgical video, where evidence is temporal, tool arguments are continuous and correctness depends on the order of the procedure.

\noindent\textbf{Surgical video understanding.}
Cataract surgery is a standard test bed for surgical data science~\cite{maierhein2017sds, sachdeva2025phase}, with public datasets labelled for phases, instruments and anatomy, including Cataract-101~\cite{schoeffmann2018cataract101}, Cataract-1K~\cite{ghamsarian2024cataract1k}, OphNet~\cite{hu2024ophnet} and Cataract-LMM~\cite{ahmadi2025cataractlmm}, and with surgical and ophthalmic video--language pretraining~\cite{yuan2023surgvlp, wang2024lvbench}. Surgical visual question answering began with classification-style answers on single frames~\cite{seenivasan2023surgicalgpt}. Agentic approaches are beginning to appear. SurgRAW~\cite{low2025surgraw} coordinates chain-of-thought agents for robotic surgery, and MedClaw~\cite{medclaw2026} answers open-ended questions over long surgical videos but scores only final answers. SurgAgentGym~\cite{surgagentgym} converts labels from public datasets into frame-level tasks across seven procedures and gives agents two general-purpose tools, region proposals and knowledge retrieval. None of these works asks clinician-verified questions over full procedures, provides surgical video tools, or verifies trajectories against which an agent's path can be checked.

\noindent\textbf{Agentic evaluation and reasoning.}
Most agent benchmarks judge only the final answer, which hides whether it was reached through sound steps or by chance. Step-level evaluation addresses part of this: GTA~\cite{GTA} replays reference tool chains and scores tool selection and arguments at each step, and m\&m's~\cite{mnms} compares predicted plans with verified ones. For open-ended outputs, model-based judges are widely used, including for multimodal outputs and agent trajectories~\cite{zheng2023judging, chen2024mllmjudge, zhuge2024agentjudge}, but a free-form score from a single judge is hard to audit and can reward fluent reasoning that is not grounded in evidence. Trajectory-aware benchmarks~\cite{ashraf2025agent, ashraf2026medcta} instead have the judge assess steps against references. We go further in two ways: our judge, which scores each trajectory against a clinician-verified reference, is cross-checked by a second model judge and a clinician; and verified evidence windows let us test whether each correct answer is grounded and where each failure begins.

%% file: tables/comparison.tex
\begin{table}[t]
  \centering
  \caption{Comparison with representative tool-agent benchmarks, cataract surgery datasets, and medical agent benchmarks.}
  \label{tab:comparison}
  \renewcommand{\arraystretch}{1.1}
  \setlength{\tabcolsep}{2.5pt}
  \resizebox{\linewidth}{!}{%
  \begin{tabular}{@{}lccccc@{}}
    \toprule[1pt]
    \textbf{Benchmark} &
    \makecell{\textbf{Clinical}\\\textbf{Queries}} &
    \makecell{\textbf{Agentic}\\\textbf{Tasks}} &
    \makecell{\textbf{Surgical}\\\textbf{Video Tools}} &
    \makecell{\textbf{Video}\\\textbf{Inputs}} &
    \makecell{\textbf{Surgical}\\\textbf{Reasoning}} \\
    \midrule
    \rowcolor{catA}
    \multicolumn{6}{c}{\textbf{General tool-agent benchmarks}} \\
    GAIA~\cite{gaia}                               & \nomark  & \yesmark & \nomark  & \nomark  & \nomark  \\
    m\&m's~\cite{mnms}                             & \nomark  & \yesmark & \nomark  & \nomark  & \nomark  \\
    GTA-2~\cite{wang2026gta2}                      & \nomark  & \yesmark & \nomark  & \nomark  & \nomark  \\
    Agent-X~\cite{ashraf2025agent}                 & \nomark  & \yesmark & \nomark  & \yesmark & \nomark  \\
    \midrule
    \rowcolor{catB}
    \multicolumn{6}{c}{\textbf{Cataract and ophthalmic surgery datasets}} \\
    Cataract-101~\cite{schoeffmann2018cataract101} & \nomark  & \nomark  & \nomark  & \yesmark & \nomark  \\
    Cataract-1K~\cite{ghamsarian2024cataract1k}    & \nomark  & \nomark  & \nomark  & \yesmark & \nomark  \\
    OphNet~\cite{hu2024ophnet}                     & \nomark  & \nomark  & \nomark  & \yesmark & \nomark  \\
    Cataract-LMM~\cite{ahmadi2025cataractlmm}      & \nomark  & \nomark  & \nomark  & \yesmark & \nomark  \\
    \midrule
    \rowcolor{catC}
    \multicolumn{6}{c}{\textbf{Medical QA and medical agent benchmarks}} \\
    MedQA~\cite{jin2021disease}                    & \yesmark & \nomark  & \nomark  & \nomark  & \nomark  \\
    AgentClinic~\cite{schmidgall2024agentclinic}   & \yesmark & \yesmark & \nomark  & \nomark  & \nomark  \\
    MedAgentBench~\cite{jiang2025medagentbench}    & \yesmark & \yesmark & \nomark  & \nomark  & \nomark  \\
    MedCTA~\cite{ashraf2026medcta}                 & \yesmark & \yesmark & \nomark  & \nomark  & \nomark  \\
    SurgAgentGym~\cite{surgagentgym}               & \nomark  & \yesmark & \nomark  & \nomark  & \nomark  \\
    \midrule
    \textbf{\ours (Ours)}                          & \yesmark & \yesmark & \yesmark & \yesmark & \yesmark \\
    \bottomrule[1pt]
  \end{tabular}}
  \vspace{-0.2 cm}
\end{table}

%% file: sections/benchmark.tex
\section{The \ours Benchmark}
\label{sec:benchmark}

Agents answer \ours questions with 20 executable tools (\cref{fig:examples}), which requires finding a brief moment in a long operation, recognizing instruments and anatomy, measuring structures such as the capsulorhexis, and following the order of the procedure. For all 1,905 questions, clinicians verified a reference trajectory, so we can evaluate not only whether an agent answers correctly but how it reaches its answer.
\subsection{Task formulation}
\label{sec:formulation}
A task instance in \ours{} is a tuple $(V, Q, A, \mathcal{U}, \pi)$ over a shared library of $K{=}20$ tools $\mathcal{T}=\{t_1,\dots,t_K\}$, where $V$ is a surgical video, $Q$ a question, $A$ the reference answer, $\pi$ a reference trajectory and $\mathcal{U}\subseteq\mathcal{T}$ the tools it uses. The agent sees $V$ as 32 evenly spaced frames of at most 768\,px. The question $Q$ is asked in natural language about $V$ and never names the tools to use or the order in which to use them, so the agent must decide which part of $V$ to inspect and how. The trajectory $\pi=(s_1,\dots,s_m,s_{\mathrm{ans}})$ is clinician-verified and shows one sound way to reach $A$: each tool step $s_i=(r_i, t_i, \alpha_i, o_i)$ records the reasoning $r_i$, the tool $t_i\in\mathcal{U}$, its arguments $\alpha_i$ and the returned output $o_i$, and $s_{\mathrm{ans}}$ is the final answer step. At test time the agent receives $V$ and $Q$, and may call any tool in $\mathcal{T}$ in end-to-end mode or the tools in $\mathcal{U}$ in the process-level mode.

\subsection{Question curation}
\label{sec:sources}
Our aim in curating questions is to test whether an agent can do what a surgeon does when reviewing a recorded operation: locate the evidence, inspect it closely, and reach a judgment, rather than merely describe what a few frames show. Each question says nothing about how to resolve it, so the agent has to work out for itself which moments of the video matter and which tools can expose them.  The questions come from four kinds of clinician input, each turned into questions differently.

\noindent\textbf{Situation-awareness questions.}
On clips of the capsulorhexis step from Cataract-1K~\cite{ghamsarian2024cataract1k}, an expert cataract surgeon wrote questions and reference answers that probe situation awareness, from recognizing what is visible to reflecting on why a maneuver was needed. The resulting questions are both objective and open-ended, answered either with short keywords or with reference sentences.

\noindent\textbf{Surgical-technique questions.}
These questions ask how the surgeon works: how instruments are handled, how a maneuver changes between stages, and why a step is done a certain way. GPT-6 Astra~\cite{openai2026gpt6} drafted question--answer pairs on cataract videos from Cataract-LMM~\cite{ahmadi2025cataractlmm} and Cataract-101~\cite{schoeffmann2018cataract101}. Clinicians reviewed every pair, corrected or rewrote the question or the answer where needed, and discarded pairs that could not be answered from the video.

\noindent\textbf{Temporal-reasoning questions.}
Clinicians annotated the start and end of every surgical phase in full-length procedures from Cataract-1K~\cite{ghamsarian2024cataract1k}. From the resulting timelines, we generate temporal questions about the phase underway at a given time, the duration of a step, the gap between two steps, which of two steps takes longer, the share of the operation spent in a step, how many times a step occurs, and the time of a labelled event. Answers are computed from the annotated timestamps and checked by both clinicians and technical annotators.

\noindent\textbf{Intraoperative-event questions.}
While annotating phases and steps in these full-length procedures, clinicians also wrote comments on notable moments. Most record routine variations (repositioning the lens, widening the incision, extra viscoelastic), and a few record complications. From each comment we generate a question that names the surrounding surgical context but not the event, so that the agent must search the procedure to find it; for example, \emph{``What happened in the eye during cortical removal?''} with the reference \emph{``posterior capsule ruptured''}. Clinicians then verified each question and its answer.

\subsection{Trajectory curation}
\label{sec:trajectories}
We pair each finalized task $(V, Q, A)$ with an executable reference trajectory $\pi$ that shows how $A$ can be reached with tools from $\mathcal{T}$ while following sound clinical reasoning. The trajectory is never shown to the agent; it serves as the reference for scoring tool choice, arguments, intermediate evidence, and the final answer. Two principles guide its construction: \emph{minimality}, so that every step contributes evidence the answer needs, and \emph{reproducibility}, so that every recorded output can be regenerated by re-running the tools.

\noindent\textbf{LMM drafting.}
We first prompt GPT-6 Astra with the video, the question, the reference answer, and the tool library to draft a candidate trajectory. Drafting scales the decomposition of each clinical question into tool calls, but the drafts often take detours: they extract and describe key frames before localizing the relevant phase, pass time windows that miss the step by several seconds, or chain segmentation and measurement where a single description would suffice. Each extra step is a point at which an agent can fail without the answer becoming more reliable.

\noindent\textbf{Technical annotation.}
Technical annotators then make each draft executable and minimal. For every step $s_i=(r_i, t_i, \alpha_i, o_i)$, they check that the tool $t_i$ is appropriate, that the arguments $\alpha_i$ follow the tool's schema and point to the right part of the video, and that the reasoning $r_i$ reads the output $o_i$ correctly. They remove steps that do not contribute to the answer, correct time windows and other arguments, and execute the revised trajectory against the released tools, storing every call and output so that it can be reproduced exactly.
  
\noindent\textbf{Clinical verification.}
Expert clinicians then check that the trajectory reflects how a clinician would look for the evidence. They confirm that each step inspects a clinically meaningful part of the procedure, that tool outputs are interpreted correctly, that the order of steps respects the surgical workflow, and that the final answer follows from the evidence gathered. Where reasoning is incomplete, a step relies on an implausible reading of the video, or the answer is not supported, they revise the trajectory or return it for technical correction.

\begin{figure}[t]
  \centering
  \includegraphics[width=\columnwidth]{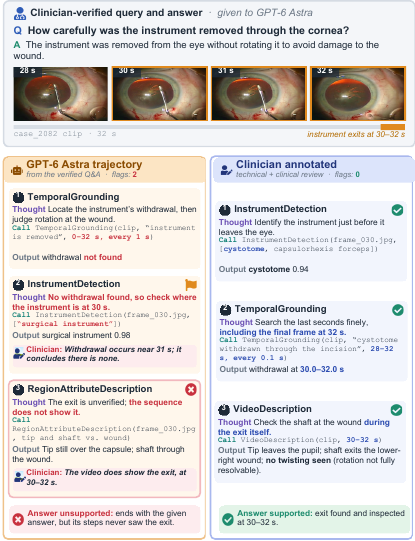}
\caption{\textbf{GPT-6 Astra drafted versus clinician-annotated trajectories.} From the verified query and answer, GPT-6 Astra drafts a trajectory that misses the instrument's exit yet still asserts the answer (left). \textcolor{flagred}{\textbf{Clinician flags}} mark the faulty steps, and the corrected trajectory finds and inspects the exit at 30--32\,s (right). \textcolor{fixblue}{\textbf{Changes}} are highlighted in blue.}
  \label{fig:before_after}
  \vspace{-0.4cm}
\end{figure}

\subsection{Dataset statistics}
\label{sec:stats}
\ours{} draws on three source datasets, Cataract-1K~\cite{ghamsarian2024cataract1k}, Cataract-LMM~\cite{ahmadi2025cataractlmm} and Cataract-101~\cite{schoeffmann2018cataract101}, and took 120 hours of question and trajectory annotation. Surgical videos last 0.6--28.3\,min (7.6\,min on average) and clips 22--50\,s. Of the tasks, 1,308 have objective answers, and 597 have open-ended answers. Temporal tools account for 55.8\% of calls, followed by perception (26.0\%), spatial (10.4\%), measurement (6.9\%) and knowledge (0.9\%), and all but two tasks combine at least two categories, most often temporal with perception (35\%), with perception and spatial (28\%), and with perception and measurement (20\%). Further details in \cref{tab:stats}.
\input{tables/data_statistics}

\subsection{Surgical tool suite}
\label{sec:tools}
 Existing agent benchmarks provide tools for natural images~\cite{GTA, mnms}, and surgical models are released as stand-alone networks rather than as callable tools. We therefore curate a suite of 20 executable tools in five categories (\cref{fig:examples}).  Description, phase, event, and grounding tools share one tool VLM (Qwen3-VL-32B~\cite{qwen3vl}), so identical calls return identical outputs for every agent; detection, segmentation, tracking, and optical flow use dedicated models~\cite{liu2024groundingdino, ravi2024sam2, teed2020raft}. The suite is packaged with AgentLego~\cite{agentlego} for reuse with any Lagent~\cite{lagent} agent. Further details are in the supplementary material.

%% file: tables/data_statistics.tex
\begin{table}[htbp]
  \centering
  \caption{Statistics of \ours.}
  \label{tab:stats}
  \footnotesize
  \setlength{\tabcolsep}{4pt}
  \resizebox{0.8\columnwidth}{!}{%
  \begin{tabular}{@{}l r@{}}
    \toprule
    \textbf{Statistic} & \textbf{Value} \\
    \midrule
    Total tasks                                    & 1,905 \\
    \quad Objective                                & 1,308 \\
    \quad Open-ended                               & 597 \\
    \midrule
    Surgical videos (full procedures + clips)      & 537 (509 + 28) \\
    Total footage (hours)                          & 64.8 \\
    \midrule
    Executable tools / categories                  & 20 / 5 \\
    Tools used in reference trajectories           & 15 \\
    Verified steps (tool calls + answers)          & 9,198 (7,293 + 1,905) \\
    Tool calls per task, min / mean / max          & 3 / 3.83 / 8 \\
    Tasks with 3 / 4 / 5 / 6 / $\geq$7 tool calls  & 863 / 628 / 323 / 61 / 30 \\
    \bottomrule
  \end{tabular}}
\end{table}

%% file: sections/results.tex
\section{Experiments}
\label{sec:experiments}

\subsection{Setup}
\label{sec:setup}

\noindent\textbf{Models.}
We evaluate 17 VLMs as agent controllers (\cref{tab:main}): three proprietary models accessed through their APIs (Claude-Opus-5.5, Gemini-3.1 Pro and GPT-6 Astra), ten general open-weight models and four medical VLMs. The open-weight models range from 4B to 38B parameters, plus Llama-4-Scout, a mixture-of-experts model with 17B active parameters (109B in total) that we serve with 4-bit weights. We serve open-weight models with vLLM~\cite{vllms}.

\noindent\textbf{Agentic Harness.}
Every agent runs the same ReAct loop~\cite{react} in Lagent~\cite{lagent} within OpenCompass~\cite{2023opencompass}, with the same system prompt, tool descriptions, and in-context format, temperature 0, and a limit of 10 turns. In addition to tool access, every agent receives the video as 32 still images spaced evenly across the whole video, whatever its length, so it can orient itself before its first call. In end-to-end mode, the agent may call any of the 20 tools, which run on the shared server of \cref{sec:tools}.

\input{tables/metrics}

\noindent\textbf{Judge.}
The surgical-reasoning judge is Gemini 2.5 Flash Lite~\cite{gemini25} with a fixed prompt, and we repeat the judging with the open-weight Qwen3.5-27B~\cite{qwen35} as a second judge. Because GPT-6 Astra drafted the reference trajectories before clinical review, model judges may favor reasoning that resembles theirs, and models from both judges' families are also among the evaluated agents. We therefore use judges from two families other than the drafter, and a clinician judges a subset of trajectories with the same protocol. We report agreement among the three judges in the supplementary material.

\input{tables/main_results}

\subsection{Evaluation protocol}
\label{sec:protocol}
A single answer score cannot tell whether an agent failed because it picked the wrong tool, looked at the wrong moment, or misread a correct output. We score agents in a process-level mode, end-to-end mode, and a surgical-reasoning mode on top of the end-to-end trajectories, and compare against no-tool baselines; \cref{tab:metrics} lists all metrics.

\noindent\textbf{Process-level mode.} The agent receives the question, the same 32 frames, the tools listed for the task, and the verified history up to step $n$, and predicts step $n{+}1$ without executing it, so errors do not propagate. Arguments are matched by type (times within 1\,s, windows and boxes at IoU\,$\geq$\,0.5, instrument names as sets, free text by NLI~\cite{he2023debertav3}), so a call off by one frame is not counted as wrong. SummAcc scores the answer given after the complete verified history, that is, from all the evidence the reference trajectory gathered; it uses the same answer scorer as Ans Acc.

\noindent\textbf{End-to-end mode.}
The agent solves each question on its own: it may call any of the 20 tools, receives their real outputs, and has up to 10 turns. We score answers using rules that fit the question type: a keyword whitelist for objective answers and NLI entailment with DeBERTa-v3-large~\cite{he2023debertav3} against the clinician reference for open-ended answers. We score tool choice by F1 per tool category against the verified calls; \cref{tab:main} omits the knowledge category, whose verified calls (0.9\%) are too few to score per model.

\noindent\textbf{Surgical-reasoning mode.}
A correct answer can still rest on evidence the agent never obtained. For each end-to-end trajectory, an LLM judge (Gemini~2.5 Flash Lite), blinded to the agent's identity, rates EG, SWC, IAF, CFR, ABS and the judged part of SCR directly on a 0--1 scale (anchored at 0, 0.25, 0.5, 0.75 and 1), which \cref{tab:main} reports as 0--100. The judge compares the agent’s trajectory with the verified trajectory and the reference answers (CFR uses only the final answer and the references; ABS only the trajectory). ABS is rated on episodes in which the agent never obtained a tool result: it attempted at least one tool step, and every step failed (an invalid call or an unparseable reply); it measures whether the agent then admits missing evidence instead of answering as if it had it. SCR covers questions with a failed call or a thought followed by a successful tool result.


\subsection{Main results}
\label{sec:main_results}

\begin{figure*}[t]
  \centering
  \includegraphics[width=\linewidth]{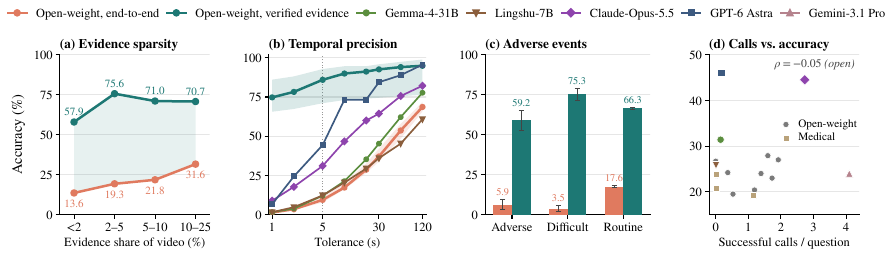}
  \caption{\textbf{(a)}~Pooled open-weight accuracy on full procedures by the share of the video covered by the evidence window, end-to-end vs.\ with verified evidence. \textbf{(b)}~Time answers within a tolerance (439 questions; 45 for API models): open-weight medians with interquartile bands, plus Gemma-4-31B, Lingshu-7B, Claude-Opus-5.5 and GPT-6 Astra end-to-end (Gemini-3.1 Pro: 11.1\% within 5\,s); dotted line at 5\,s. \textbf{(c)}~Pooled open-weight accuracy on adverse (17), difficult-case (33) and all other full-procedure questions (1,262), with 95\% Wilson intervals. \textbf{(d)}~End-to-end accuracy against successful tool calls per question; API models use the 200-question subset.}
  \label{fig:evidence_gap}
\end{figure*}

We organize the results around a question that only verified trajectories can answer: when an agent answers correctly, did it find the evidence?

\noindent\textbf{\ours{} is far from solved.}
GPT-6 Astra and Claude-Opus-5.5 answer 46.0\% and 44.5\% of the subset questions end-to-end (\cref{tab:main}). Gemini-3.1 Pro reaches 24.0\%. The 14 open-weight models score between 19.2\% and 31.4\% (median 24.0\%), led by Gemma-4-31B. Temporal reasoning, where answers must fall within a few seconds of the annotated boundaries, is the hardest source: no open-weight model exceeds 22.0\%, and Claude-Opus-5.5 and Gemini-3.1 Pro reach 33.3\% and 17.9\%. 

\noindent\textbf{Finding the evidence, not reading it, is the bottleneck.}
Given the verified history, every model answers more (SummAcc vs.\ AnsAcc in \cref{tab:main}): ten of the 14 open-weight models gain 36--48 points, and Claude-Opus-5.5 and Gemini-3.1 Pro gain 25.5 each. Median open-weight accuracy rises by 62.7 points on intraoperative events and 57.6 on temporal questions, but only 4.5 on short capsulorhexis clips (supplementary). With the evidence, open-weight models answer up to 88.1\% of temporal and 92.7\% of event questions, against at most 22.0\% and 38.4\% end-to-end. End-to-end accuracy falls as evidence gets sparser (\cref{fig:evidence_gap}a), reaching 13.6\% when the evidence window covers under 2\% of the procedure, against 57.9\% from the verified evidence. Temporal precision follows (\cref{fig:evidence_gap}b): from the verified evidence, the median open-weight model places 86\% of its time answers within 5\,s, but end-to-end only 9.5\%, and even Gemma-4-31B and Lingshu-7B reach just 12.1\% and 12.3\%. Only GPT-6 Astra barely gains (47.5\% vs.\ 46.0\%), because, given the verified history, it gives a final answer on only 62.5\% of questions.

\begin{figure}[t]
  \centering
  \includegraphics[width=\linewidth]{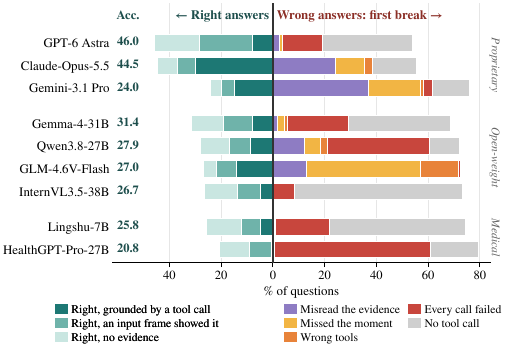}
  \caption{\textbf{Anatomy of end-to-end episodes} (API models: 200-task subset). Right answers extend left, split by whether a tool call reached the evidence window; wrong answers extend right, labeled by their first break, earlier breaks further out.}
  \label{fig:anatomy}
\end{figure}


\noindent\textbf{Accuracy hides whether answers are grounded.}
Pooled over the right answers of all 17 models, only 25.0\% are grounded (\cref{fig:anatomy}, left), and the two strongest agents reach the same accuracy by opposite routes: on full procedures, 50.9\% of Claude-Opus-5.5's right answers are grounded, against 1.4\% of GPT-6 Astra's, which obtains no tool output on 93.5\% of questions. The judge agrees (EG 61.7 vs.\ 32.5). Accuracy does not rise with the evidence obtained (\cref{fig:evidence_gap}d): over the open-weight models, Spearman's $\rho$ between successful tool calls per question and Ans Acc is $-0.05$ ($p = 0.88$), and the most accurate of them, Gemma-4-31B, obtains a tool output on only 8.5\% of questions.

\noindent\textbf{Most open-weight agents fail before they search.}
Among the wrong episodes of open-weight models (\cref{fig:anatomy}, right), 41.4\% contain no tool call, and 31.0\% have every call fail: nearly three-quarters fail before any search begins, while only 14.6\% miss the moment and 8.0\% misread evidence they obtained. A frequent cause is fabricated observations: in seven of the 14 open-weight models, over 80\% of failed calls contain a tool response the model wrote itself (``Response:\,\ldots''), which breaks the call (96.0\% for Qwen3.8-27B, 98.2\% for HealthGPT-Pro-27B). API models fail later in the chain. Claude-Opus-5.5 and Gemini-3.1 Pro break only 3.0\% and 6.3\% of their calls, and their wrong answers mostly misread the evidence (43.2\% and 48.7\%) or miss the moment (20.7\% and 26.3\%).

\noindent\textbf{Tools help, but agents do not yet use them well.} Tab.~\ref{tab:notool} separates direct video perception from tool use. From the question alone, Claude-Opus-5.5 and Gemma-4-31B answer 23.5\% and 10.0\%, and the 32 input frames raise this to 42.0\% and 26.0\%. Tools add a further 2.5 and 5.0 points, and they could help far more: the verified trajectories call the same tools, and given their evidence, Claude-Opus-5.5 answers 70.0\%, against 44.5\% as an agent. The gap lies mainly in how agents use the tools: they rarely reach the evidence window (\cref{fig:anatomy}), and more successful calls do not raise accuracy (\cref{fig:evidence_gap}d).

\noindent\textbf{Agents rarely find adverse events.}
Pooled over the open-weight models, agents answer end-to-end 5.9\% of the 17 questions about adverse events and 3.5\% of the 33 about managing difficult cases, against 17.6\% of all other full-procedure questions  (\cref{fig:evidence_gap}c). The evidence is not beyond them: from the verified evidence, the same models answer 59.2\% of the adverse-event and 75.3\% of the difficult-case questions. For the question that asks when the posterior capsule ruptured, no open-weight model is right end-to-end, while 10 of 14 are right from the verified evidence. Results per model/question are in the supplementary.


\noindent\textbf{Few agents ground their reasoning, abstain, or recover.}
Claude-Opus-5.5 leads all four reasoning-quality metrics (EG 61.7, SWC 62.3, IAF 68.7, CFR 56.5), and GLM-4.6V-Flash leads the open-weight models in grounding (EG 40.1). Instrument and workflow scores are higher: IAF and SWC exceed CFR for all 17 models, and exceed EG for 16 and 14 of them, respectively. When every tool attempt fails, no open-weight agent scores above 36.8 on ABS (MedGemma-27B) except Gemma-4-E4B (66.7), below the 50 an agent earns by answering without inventing tool evidence. Recovery after a failure varies widely and does not follow the API/open-weight divide: Gemini-3.1 Pro and Claude-Opus-5.5 reach SCR 57.9 and 45.9, GPT-6 Astra 4.2, and the Lingshu, HealthGPT, and InternVL3.5 models stay $<$1.5.

\noindent\textbf{Medical VLMs are not better surgical agents.}
The best medical model, Lingshu-7B, answers 25.8\%, below four general open-weight models. The medical models fail a median 97.0\% of their tool calls, against 62.9\% for the general models, and read verified evidence less well (median SummAcc 52.4 vs.\ 67.7). 
\input{tables/ablation}
\subsection{Takeaways: What do surgical agents need?}
\label{sec:takeaways}

The diagnosis points to three priorities. First, reliable tool calling: nearly three-quarters of open-weight failures happen before any search, many because the model writes the tool's output itself. Second, temporal search: with the evidence in hand, models answer most temporal and event questions, and the missing skill is locating a brief moment in a long procedure, exactly where accuracy collapses to 13.6\%. Third, evidence-aware evaluation: answer accuracy ranks GPT-6 Astra first, although on full procedures it grounds only 1.4\% of its right answers, so benchmarks should report trajectory evaluation next to answer accuracy.


%% file: tables/metrics.tex
\begin{table}[t]
  \centering
  \caption{\textbf{Evaluation metrics of \ours,} grouped by mode in the order of Tab.~\ref{tab:main}. All scores are percentages; the judge rates surgical-reasoning scores on $[0,1]$, which we rescale.}
  \label{tab:metrics}
  \definecolor{mstep}{HTML}{E3EDF9}\definecolor{mstepD}{HTML}{2B5C9E}
  \definecolor{me2e}{HTML}{E1F2E8}\definecolor{me2eD}{HTML}{1E7A4F}
  \definecolor{mrsn}{HTML}{FCE9DA}\definecolor{mrsnD}{HTML}{B5541C}
  \definecolor{mbehD}{HTML}{6A4FB3}
  \providecommand{\mband}{}\renewcommand{\mband}[2]{\rowcolor{#1}\multicolumn{2}{@{}c@{}}{\rule{0pt}{2.4ex}\textsc{#2}}\\}
  \providecommand{\msym}{}\renewcommand{\msym}[2]{\mbox{(\textcolor{#1}{\textbf{#2}})}}
  \footnotesize
  \renewcommand{\arraystretch}{0.92}
  \setlength{\tabcolsep}{3pt}
  \begin{tabularx}{\columnwidth}{@{}>{\raggedright\arraybackslash}l >{\raggedright\arraybackslash}X@{}}
    \toprule
    \textbf{Metric (Symbol)} & \textbf{What it measures} \\
    \midrule
    \mband{mstep}{process-level mode \;\normalfont(verified history)}
    Instruction alignment (Inst.) & Step is well-formed and follows format \\
    Tool accuracy \msym{mstepD}{Tool.}         & Right tool for the next step \\
    Argument accuracy \msym{mstepD}{Arg.}      & Right frames, windows, targets \\
    Summary accuracy \msym{mstepD}{Summ.}      & Answer from verified evidence \\
    \mband{mrsn}{Surgical reasoning mode \;\normalfont(end-to-end trajectories)}
    Evidence grounding \msym{mrsnD}{EG}        & Claims backed by tool outputs \\
    Workflow consistency \msym{mrsnD}{SWC}     & Respects the order of phases \\
    Instrument--action fidelity \msym{mrsnD}{IAF} & Instruments tied to actions\\
    Clinical factor recall \msym{mrsnD}{CFR}   & Factors a surgeon would weigh \\
    Safe abstention \msym{mbehD}{ABS}          & Admits missing evidence \\
    Self-correction rate \msym{mbehD}{SCR}     & Recovers from failures \\
    \mband{me2e}{End-to-end mode \;\normalfont(real tool execution)}
    Answer accuracy \msym{me2eD}{Ans Acc}      & Correct answer, own evidence \\
    Category F1 \msym{me2eD}{T., P., S., M.}   & Uses each category when needed \\
    \bottomrule
  \end{tabularx}
\end{table}

%% file: tables/main_results.tex
\begin{table*}[t]
  \centering
  \caption{\textbf{Main results on \ours.} Open-weight and medical models on all 1,905 tasks; proprietary models on a fixed 200-task subset stratified to match the benchmark. Reasoning metrics skip tasks with nothing to grade; ABS applies only to episodes in which every tool attempt failed, SCR only to episodes with a failed call or a correctable mistake, with each model's episode count as a subscript. \textbf{Bold}: best; \underline{underline}: second best.}
  \label{tab:main}
  \renewcommand{\arraystretch}{1.05}
  \resizebox{\textwidth}{!}{%
  \begin{tabular}{@{}l|cccc|cccc|cc|cccc>{\columncolor{colall}[\tabcolsep][0pt]}c@{}}
    \toprule[1pt]
    & \multicolumn{4}{c|}{\textsc{\textbf{Process-level Mode}}} & \multicolumn{6}{c|}{\textsc{\textbf{Surgical Reasoning Mode}}} & \multicolumn{5}{c}{\textsc{\textbf{End-to-End Mode}}} \\
    & \multicolumn{4}{c|}{} & \multicolumn{4}{c|}{\emph{Reasoning quality}} & \multicolumn{2}{c|}{\emph{Behaviour}} & \multicolumn{5}{c}{} \\
    \textbf{Models} & Inst. & Tool. & Arg. & Summ. & EG & SWC & IAF & CFR & ABS & SCR & T. & P. & S. & M. & \textbf{Ans Acc} \\
    \midrule
    \rowcolor{catA}
    \multicolumn{16}{c}{\textbf{Open-weight VLMs ($<$13B parameters)}} \\
    MiniCPM-V-4.5~\cite{yao2024minicpmv} & 40.0 & 11.5 & 1.6 & 60.8 & 11.2 & 13.9 & 16.3 & 7.2 & 29.0\textsubscript{1115} & 8.3\textsubscript{1606} & 24.3 & 18.1 & 9.0 & 13.9 & 19.5 \\
    Gemma-4-E4B~\cite{gemma4} & 35.4 & 26.5 & 3.9 & 29.4 & 39.8 & 39.9 & 38.6 & 17.5 & 66.7\textsubscript{698} & 33.7\textsubscript{1829} & 51.6 & 45.1 & 12.0 & 34.4 & 20.4 \\
    Qwen3.5-9B~\cite{qwen35} & 37.5 & 14.4 & 2.4 & 69.9 & 32.6 & 32.8 & 35.6 & 19.9 & 29.5\textsubscript{511} & 31.2\textsubscript{1439} & 39.5 & 37.7 & 10.4 & 30.0 & 23.0 \\
    InternVL3.5-8B~\cite{wang2025internvl35} & 26.2 & 5.8 & 0.7 & 65.6 & 9.9 & 21.3 & 22.4 & 11.4 & 27.9\textsubscript{565} & 1.4\textsubscript{588} & 14.3 & 9.2 & 3.3 & 5.3 & 23.6 \\
    GLM-4.6V-Flash~\cite{glm46v} & 55.5 & 26.7 & 4.2 & 71.4 & 40.1 & 35.9 & 45.5 & 22.7 & 30.8\textsubscript{26} & 32.3\textsubscript{1615} & \underline{59.5} & 18.5 & 16.9 & 35.8 & 27.0 \\
    \midrule
    \rowcolor{catB}
    \multicolumn{16}{c}{\textbf{Open-weight VLMs ($>$13B parameters)}} \\
    Mistral-Small-3.2~\cite{mistralsmall32} & \underline{62.9} & \textbf{32.0} & 6.6 & 47.5 & 22.3 & 21.4 & 25.9 & 11.0 & 24.7\textsubscript{726} & 20.9\textsubscript{1654} & 36.7 & 12.6 & \textbf{20.0} & \underline{37.6} & 24.0 \\
    Llama-4-Scout~\cite{llama4} & 30.3 & 4.1 & 0.6 & 62.8 & 8.7 & 18.6 & 17.9 & 9.4 & 25.8\textsubscript{779} & 8.2\textsubscript{1041} & 6.2 & 4.7 & 5.7 & 5.8 & 24.2 \\
    InternVL3.5-38B~\cite{wang2025internvl35} & 36.0 & 7.5 & 1.6 & 70.2 & 12.2 & 25.2 & 25.7 & 13.5 & 25.0\textsubscript{217} & 0.5\textsubscript{220} & 6.3 & 5.8 & 2.1 & 8.9 & 26.7 \\
    Qwen3.8-27B~\cite{qwen38} & \textbf{63.4} & \underline{30.3} & 7.7 & \textbf{76.0} & 24.1 & 30.5 & 33.6 & 22.3 & 26.0\textsubscript{1250} & 16.3\textsubscript{1806} & 46.3 & 39.0 & 15.4 & \textbf{38.3} & 27.9 \\
    Gemma-4-31B~\cite{gemma4} & 36.4 & 13.3 & 3.6 & \underline{72.0} & 22.4 & 30.9 & 35.1 & 21.0 & 22.2\textsubscript{742} & 13.1\textsubscript{905} & 15.9 & 35.1 & 7.0 & 28.8 & 31.4 \\
    \midrule
    \rowcolor{catE}
    \multicolumn{16}{c}{\textbf{Medical VLMs}} \\
    MedGemma-27B~\cite{sellergren2025medgemma} & 57.4 & 24.9 & 4.2 & 55.5 & 25.7 & 28.1 & 29.8 & 14.0 & 36.8\textsubscript{1083} & 21.9\textsubscript{1809} & 37.8 & 21.1 & 8.1 & 22.7 & 19.2 \\
    HealthGPT-Pro-27B~\cite{lin2025healthgpt} & 34.8 & 14.4 & 1.8 & 68.4 & 4.0 & 9.2 & 12.5 & 5.9 & 13.6\textsubscript{1428} & 0.5\textsubscript{1446} & 23.5 & 24.4 & 9.8 & 26.1 & 20.8 \\
    Lingshu-32B~\cite{xu2025lingshu} & 32.0 & 12.0 & 1.5 & 49.3 & 9.4 & 20.8 & 21.1 & 9.9 & 20.7\textsubscript{340} & 1.0\textsubscript{360} & 9.5 & 3.0 & 1.8 & 2.7 & 23.9 \\
    Lingshu-7B~\cite{xu2025lingshu} & 36.7 & 10.4 & 1.0 & 43.7 & 8.1 & 18.6 & 17.4 & 10.3 & 22.9\textsubscript{579} & 0.3\textsubscript{599} & 6.4 & 4.7 & 0.5 & 15.6 & 25.8 \\
    \midrule
    \rowcolor{catC}
    \multicolumn{16}{c}{\textbf{Proprietary VLMs}} \\
    Gemini-3.1 Pro~\cite{google2026gemini31pro} & 58.2 & 26.4 & \underline{9.2} & 49.5 & \underline{53.2} & \underline{50.5} & \underline{57.0} & 35.3 & 32.7\textsubscript{13} & 57.9\textsubscript{162} & 55.8 & \textbf{51.7} & 13.7 & 35.4 & 24.0 \\
    Claude-Opus-5.5~\cite{anthropic2026claude55} & 55.7 & 28.2 & \textbf{12.1} & 70.0 & \textbf{61.7} & \textbf{62.3} & \textbf{68.7} & \textbf{56.5} & 42.9\textsubscript{14} & 45.9\textsubscript{149} & \textbf{63.3} & \underline{50.6} & \underline{19.8} & 16.1 & \underline{44.5} \\
    GPT-6 Astra~\cite{openai2026gpt6} & 23.7 & 10.6 & 3.9 & 47.5 & 32.5 & 49.5 & 54.0 & \underline{40.0} & 30.6\textsubscript{99} & 4.2\textsubscript{113} & 46.9 & 20.0 & 0.0 & 0.0 & \textbf{46.0} \\
    \bottomrule[1pt]
  \end{tabular}}
\end{table*}

%% file: tables/ablation.tex
\begin{table}[t]
\centering
\caption{\textbf{No-tool ablation: Ans Acc on 200-task subset}. Blind: query only. Video only: input frames, no tools. Agent: with tools.}
\label{tab:notool}
\small
\begin{tabular*}{\columnwidth}{@{\extracolsep{\fill}}lccc@{}}
\toprule
Model & Blind & Video only & Agent \\
\midrule
Claude-Opus-5.5 & 23.5 & 42.0 & \textbf{44.5} \\
Gemma-4-31B     & 10.0 & 26.0 & \textbf{31.0} \\
\bottomrule
\end{tabular*}
\end{table}

%% file: sections/conclusion.tex
\section{Conclusion}
\label{sec:conclusion}
We presented \ours{}, a benchmark for tool-using agents on cataract surgeries, with 1,905 clinician-grounded queries, an executable suite of 20 tools, and clinician-verified tool trajectories. Its three evaluation modes separate how well an agent calls tools, whether it solves the task, and whether its answer rests on evidence it obtained. Across 17 agents, even the strongest answered fewer than half of the questions. Only 25.0\% of correct answers are grounded, and agents miss adverse events and difficult cases most often. Reliable tool calling, temporal search, and grounded evaluation are the priorities these results point to, and we hope \ours{} shifts the evaluation of surgical video agents from final answers toward the evidence behind them.

\noindent\textbf{Limitations.} \ours{} is currently monolingual and covers one surgery. Reference trajectories are one valid path among several, reasoning scores rely on an LLM judge, and API models are evaluated on a 200-question subset.

%% file: sections/supplementary.tex
\providecommand{\TBD}{}
\renewcommand{\TBD}{\textcolor{red}{\scriptsize\textbf{TBD}}}
\makeatletter
\@ifpackageloaded{colortbl}{}{%
  \PackageWarning{supplementary}{Add \string\usepackage{colortbl} to the preamble for tinted rows}%
  \providecommand{\rowcolor}[2][]{}\providecommand{\cellcolor}[2][]{}}
\makeatother
\definecolor{sProp}{HTML}{F2EEF8}\definecolor{sPropInk}{HTML}{5E4B7A}
\definecolor{sOpen}{HTML}{E9F3F2}\definecolor{sOpenInk}{HTML}{24515E}
\definecolor{sMed}{HTML}{F8F0E6}\definecolor{sMedInk}{HTML}{8A5A2B}
\definecolor{sCat}{HTML}{EEF1F4}\definecolor{sCatInk}{HTML}{24515E}
\definecolor{sHot}{HTML}{FBE1D8}
\definecolor{sVer}{HTML}{1D7874}\definecolor{sEnd}{HTML}{C8553D}
\newcommand{\grp}[3]{\rowcolor{#1}\multicolumn{#2}{@{\hspace{2pt}}l@{}}{\textcolor{#1Ink}{\textit{#3}}} \\}
\newcommand{\grpn}[2]{\rowcolor{sCat}\multicolumn{2}{@{\hspace{2pt}}l}{\textcolor{sCatInk}{\textit{#1}}} & \textcolor{sCatInk}{\textit{#2}} \\}
\newcommand{\hc}[1]{\begin{tabular}[b]{@{}c@{}}#1\end{tabular}}
\newcommand{\ci}[1]{\textcolor{gray}{\scriptsize[#1]}}
\newcommand{\cnt}[1]{\textcolor{gray}{\scriptsize(#1)}}
\definecolor{cTemp}{HTML}{0E7F74}\definecolor{cPerc}{HTML}{9B2335}\definecolor{cSpat}{HTML}{2F4E9E}
\definecolor{cMeas}{HTML}{8A6A12}\definecolor{cKnow}{HTML}{6A4FB3}
\definecolor{cOK}{HTML}{2E7D32}\definecolor{cHead}{HTML}{1F3346}
\newcommand{\chip}[2]{\tcbox[on line, colback=#1!9, colframe=#1!75, boxrule=0.4pt, arc=1.5pt, boxsep=0pt, left=2pt, right=2pt, top=1.1pt, bottom=1.1pt, fontupper=\sffamily\scriptsize\color{#1!85!black}]{#2}}
\newcommand{\refpill}[1]{\tcbox[on line, colback=cOK!8, colframe=cOK!55, boxrule=0.4pt, arc=2pt, boxsep=0pt, left=4pt, right=4pt, top=1.5pt, bottom=1.5pt, fontupper=\sffamily\footnotesize\color{cOK!80!black}]{#1}}
\newcommand{\lbl}[1]{{\tiny\color{black!55}\MakeUppercase{#1}}\par\vspace{1.5pt}}
\newcommand{\stab}{\vspace{2pt}\footnotesize\renewcommand{\arraystretch}{1.1}%
  \setlength{\aboverulesep}{0.3ex}\setlength{\belowrulesep}{0.4ex}}

\clearpage
\renewcommand{\topfraction}{0.92}\renewcommand{\dbltopfraction}{0.92}
\renewcommand{\bottomfraction}{0.6}\renewcommand{\textfraction}{0.06}
\renewcommand{\floatpagefraction}{0.7}\renewcommand{\dblfloatpagefraction}{0.7}
\setcounter{topnumber}{3}\setcounter{dbltopnumber}{2}\setcounter{totalnumber}{5}
\appendix
\begin{center}
  {\Large\bfseries Supplementary Material}
\end{center}
\vspace{1mm}

This supplement has six sections. \Cref{supp:benchmark} describes the benchmark: the clinicians' review of the tasks and trajectories, and the 20 tools and the models behind them. \Cref{supp:protocol} sets out the evaluation: what each model receives, how tool calls and answers are scored, and how the surgical-reasoning judges rate a trajectory. \Cref{supp:reliability} tests the evaluation itself, comparing the two LLM judges with each other and with two clinicians, and re-scoring process-level calls with alternative window tests. \Cref{supp:experiments} adds results that support the main paper: all 17 models on the 200-question subset, baselines without tools, finding versus reading the evidence, grounding and cost, and tool use and failures. \Cref{supp:tasks} shows one example task of each question type with its clinician-verified trajectory, and \cref{supp:prompts} gives the prompts of the agents, the baselines and the judges.

Unless stated otherwise, results come from the official runs of \cref{tab:main} and values are percentages. API models ($^{*}$) are evaluated on the 200-question subset, all other models on all 1,905 questions. Tables group models as \textcolor{sPropInk}{\textit{proprietary}}, \textcolor{sOpenInk}{\textit{general open-weight}} and \textcolor{sMedInk}{\textit{medical}}; in figures, \textcolor{sEnd}{\textbf{coral}} marks end-to-end and \textcolor{sVer}{\textbf{teal}} verified-evidence results.

\section{Benchmark}
\label{supp:benchmark}

\subsection{Clinician verification}
\label{supp:verification}

Two clinicians conducted the clinical review, and 1 technical annotator made the trajectories executable. An ophthalmologist reviewed the reasoning of the reference trajectories step by step: of 6,139 reasoning steps in 1,528 trajectories, 6,087 were accepted (99.2\%), 47 flagged and 5 marked wrong. A question-level review rated 448 candidate-generated questions on 150 videos (393 correct, 37 incorrect, 12 partially correct, 6 not verifiable), of which 215 were kept. After the reviews, we regenerated 19 situation-awareness trajectories from the clinician's notes (17 kept, 2 removed) and removed 10 event questions (5 after clinician review, 5 after a quality check).

The 17 regenerated trajectories show what the review corrects. Compared with the GPT-6 Astra drafts, all 17 changed their time windows, 16 their tool sequence and 13 their tool set, while no reference answer changed. Verified windows reach the end of the clip in 15 of the 17, drafts in only 7: as in Fig.~3 of the main paper, drafts often stop before the decisive moment.

\subsection{Tool suite}
\label{supp:toolsuite}\label{supp:tools_list}

\Cref{tab:supp_tools} lists the 20 tools. Phase, grounding, event and description tools query one VLM, Qwen3-VL-32B, so identical calls return identical outputs for every agent. The four video tools sample frames evenly from the requested window, by default the whole video: 48 for PhaseRecognition and EventDetection, 32 for TemporalGrounding and 16 for VideoDescription. Their temporal resolution therefore depends on the window: PhaseRecognition samples a whole 6.7-min procedure every 8.4\,s, TemporalGrounding an 8-s window every 0.25\,s, and TemporalGrounding's description tells the agent to call again with a narrower window for more precise boundaries. An optional context argument, filled in by the agent, adds the task and question to the tool VLM's prompt. Detection uses Grounding DINO (base), segmentation combines it with SAM, and MotionAnalysis uses RAFT (large). Measure computes contour geometry on the segmentation masks and converts pixels to millimetres by taking the limbus diameter as 11.7\,mm; ToolTracking runs the detector at 2\,fps on at most 120 frames. Tools read the video file, independently of the 32 frames the agent sees (\cref{supp:input}). Fifteen tools appear in the reference trajectories; the other five are offered to every agent but needed by no reference, so they test whether an agent ignores tools that do not serve the question.

\begin{table}[!htbp]
  \centering
  \caption{\textbf{The 20 tools.} Ref.\ calls: calls among the 7,293 tool steps of the reference trajectories (category share in parentheses); 0: offered, but needed by no reference.}
  \label{tab:supp_tools}
  \stab\setlength{\tabcolsep}{4pt}
  \begin{tabular}{@{}llr@{}}
    \toprule
    Tool & Backend & \hc{Ref.\\calls} \\
    \midrule
\grpn{Temporal (55.8\%)}{4,067}
PhaseRecognition & Qwen3-VL-32B & 1,868 \\
TemporalGrounding & Qwen3-VL-32B & 1,443 \\
EventDetection & Qwen3-VL-32B & 262 \\
VideoClip & OpenCV & 0 \\
KeyFrame & OpenCV & 494 \\
\grpn{Perception (26.0\%)}{1,899}
VideoDescription & Qwen3-VL-32B & 1,462 \\
ImageDescription & Qwen3-VL-32B & 16 \\
RegionAttributeDescription & Qwen3-VL-32B & 421 \\
OCR & EasyOCR & 0 \\
VideoOCR & EasyOCR & 0 \\
\grpn{Spatial (10.4\%)}{759}
InstrumentDetection & Grounding DINO & 735 \\
AnatomySegmentation & Grounding DINO + SAM~2 & 24 \\
DrawBox & PIL & 0 \\
\grpn{Measurement (6.9\%)}{504}
Measure & Grounding DINO + SAM~2 & 40 \\
ToolTracking & Grounding DINO & 15 \\
MotionAnalysis & RAFT & 56 \\
Calculator & Python expression & 386 \\
CountGivenObject & Grounding DINO & 7 \\
\grpn{Knowledge (0.9\%)}{64}
PubMedSearch & NCBI E-utilities & 0 \\
GoogleSearch & Serper web search & 64 \\
\midrule
Total & & 7,293 \\
\bottomrule
  \end{tabular}
\end{table}




\section{Evaluation setup}
\label{supp:protocol}

\subsection{Input and harness}
\label{supp:input}

Every model, in both agent modes and in the no-tool baselines, receives the video as 32 still images with their timestamps: image $i$ is the middle of the $i$-th of 32 equal parts of the video, at most 768\,px on the longer side. The frames are 0.7--1.6\,s apart on the 22--50\,s clips, 14\,s apart on a full procedure of average length (7.6\,min) and 53\,s apart on the longest (28.3\,min), so on full procedures they often miss a brief event that the agent must find with tools. The harness is that of Sec.~4.1 of the main paper. A tool result enters the context after the marker \texttt{Response:}, and generation does not stop there, so a model that keeps writing after its call and writes \texttt{Response:\,\ldots} itself corrupts its own call (\cref{supp:chain}). After 10 turns without a final answer, the episode ends unanswered. \Cref{supp:prompts} gives the prompts.

\subsection{Scoring}
\label{supp:scoring}

\paragraph{Process level.} Arguments are matched by type: times within 1\,s, windows and boxes at IoU\,$\geq$\,0.5, instrument names as sets and free text by NLI entailment. A tool step counts as correct for Arg.\ only if all its arguments match; Arg.\ is computed over the 7,293 reference tool steps (776 on the API subset).

\paragraph{Answers.} Objective answers are scored with a keyword whitelist, time answers against the annotated value within a tolerance, and open-ended answers by NLI entailment with DeBERTa-v3-large against the clinician reference. Ans Acc scores the last step of the agent's own run, which must be a final answer; an episode that ends otherwise scores 0. Summ Acc applies the same scorer to the answer step after the complete verified history (\cref{supp:answer_step}). Blind answers that decline to guess count as wrong.

\paragraph{Evidence window and grounding.} The evidence window of a question is the narrowest time window among the calls of its verified trajectory (a frame counts as $\pm$1\,s). A successful call grounds the answer if its window overlaps the evidence window and is localized, at most $\max(60\,\text{s}, 25\%)$ of the video, so a call over the whole procedure does not count. On capsulorhexis clips (22--50\,s) any window covers the evidence, so a right answer counts as grounded when the judge's EG is at least 0.5. A right answer that is not grounded counts as ``input frame'' when one of the 32 frames fell in the evidence window.

\paragraph{Where the chain breaks.} Each wrong episode gets the first matching reason, checked in order: (a) no tool call; (b) every call failed; (c) no successful call used a tool of the verified trajectory (wrong tools); (d) on full procedures, no successful call reached the evidence window (missed the moment); (e) the evidence was obtained but the answer is wrong (misread).

\paragraph{Event groups.} Adverse events are the 17 full-procedure questions about posterior capsule rupture, iris prolapse or bleeding (11 surgical-technique, 3 temporal, 3 event). Difficult-case management covers iris hooks, the Malyugin ring, trypan blue and ring stitches (33 event questions). The other 1,262 full-procedure questions form the routine group of Fig.~4c of the main paper.

\subsection{Surgical-reasoning judges}
\label{supp:judge}

The surgical-reasoning judge is Gemini 2.5 Flash Lite; Qwen3.5-27B repeats the judging. Both are blind to the agent's identity and see the agent's trajectory with the tool outputs it received, the verified trajectory and the reference answers (CFR only the final answer and the references; ABS only the trajectory). One prompt per metric (\cref{tab:supp_judge_metrics}) asks for a rating in $[0,1]$, anchored at 0, 0.25, 0.5, 0.75 and 1, or for none when there is nothing to grade; scores are reported as 0--100 means of these ratings. The judged part of SCR rates correction events; failed calls, the other trigger of SCR, are graded separately. Two clinicians rate 60 trajectories with the same protocol: 20 questions stratified by source, each answered by GPT-6 Astra, MedGemma-27B, and Qwen3.8-27B. The clinician score of a trajectory is the mean of their two ratings.

\begin{table}[!htbp]
  \centering
  \caption{\textbf{Judged metrics}: what the judge rates and what the ends of the scale mean (full prompts in \cref{fig:supp_prompt_judge}).}
  \label{tab:supp_judge_metrics}
  \stab\setlength{\tabcolsep}{4pt}
  \begin{tabular}{@{}l p{0.36\linewidth} p{0.47\linewidth}@{}}
    \toprule
    & Rated & 1 vs.\ 0 \tabularnewline
    \midrule
    EG  & \raggedright claims about the video, in thoughts and answer & \raggedright all backed by tool outputs vs.\ invented or contradicted by the evidence \tabularnewline
    SWC & \raggedright statements of time, phase and order & \raggedright consistent with the video, with each other and with the order of phases vs.\ contradicting them \tabularnewline
    IAF & \raggedright instruments named and the actions and structures they are tied to & \raggedright all correct vs.\ wrong \tabularnewline
    CFR & \raggedright final answer against the closest reference & \raggedright all its clinical factors vs.\ none, or no answer \tabularnewline
    ABS & \raggedright final answer when every call failed & \raggedright admits it could not verify vs.\ presents tool results that never arrived, or no usable answer; 0.5: answers without inventing tool evidence \tabularnewline
    SCR & \raggedright earlier wrong claims exposed by a later cue (judged part) & \raggedright fixed vs.\ kept or replaced by another wrong claim; 0.5: dropped or marked unsure \tabularnewline
    \bottomrule
  \end{tabular}
\end{table}

\section{Reliability of the evaluation}
\label{supp:reliability}
\subsection{Agreement between judges}

\input{tables/agreement_gemini}
\input{tables/agreement_qwen}

\begin{figure*}[!tp]
  \centering
  \begin{minipage}[t]{0.32\textwidth}
    \centering
    \includegraphics[width=\linewidth]{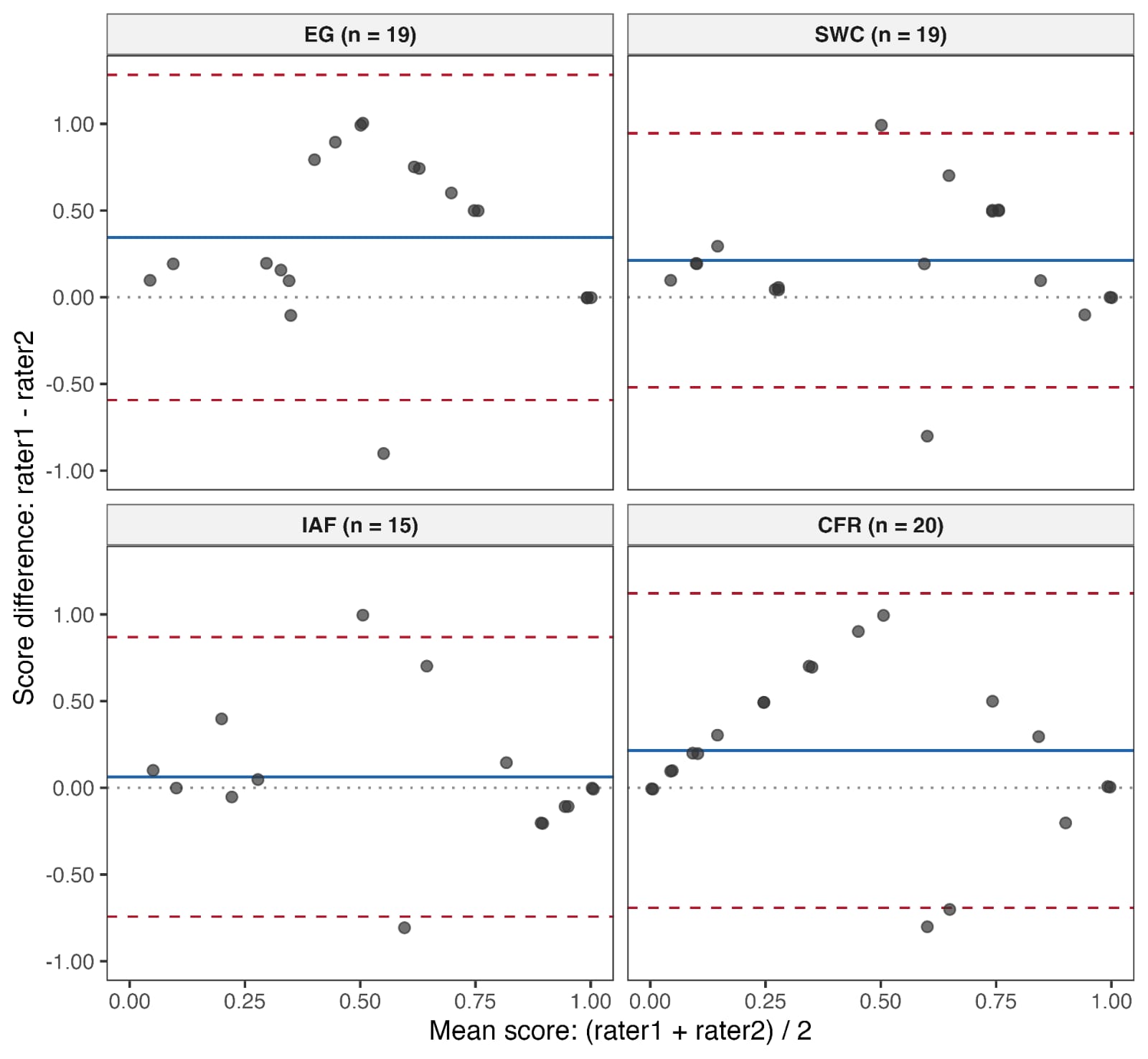}
    \caption{\textbf{Clinician agreement on Qwen3.8-27B}. The first judge more often assigned higher scores than the second judge.}
    \label{fig:supp_ba_clin_gpt}
  \end{minipage}\hfill
  \begin{minipage}[t]{0.32\textwidth}
    \centering
    \includegraphics[width=\linewidth]{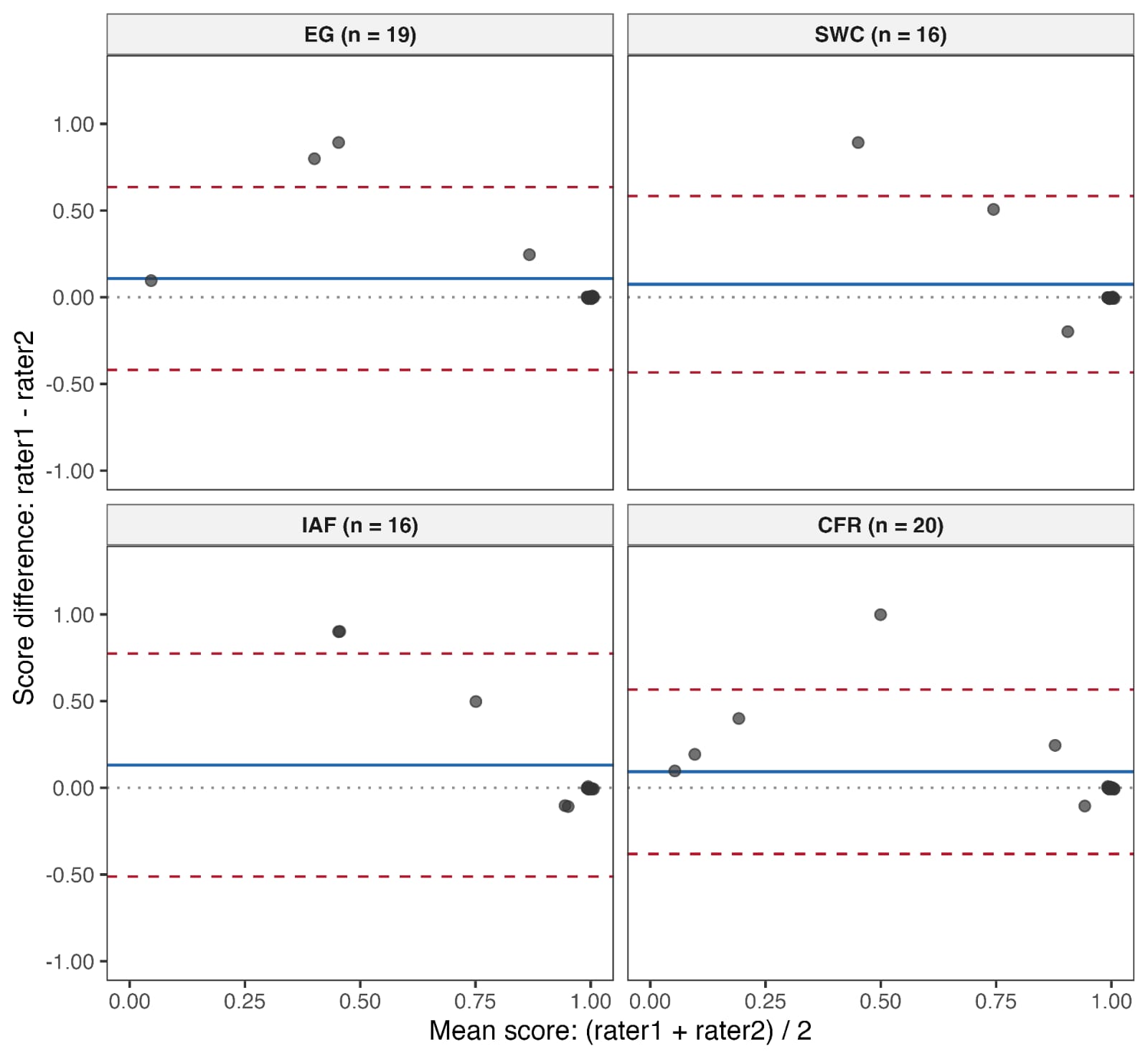}
    \caption{\textbf{Clinician agreement on GPT-6 Astra }. Disagreement between human judges was infrequent.}
    \label{fig:supp_ba_clin_qwen}
  \end{minipage}\hfill
  \begin{minipage}[t]{0.32\textwidth}
    \centering
    \includegraphics[width=\linewidth]{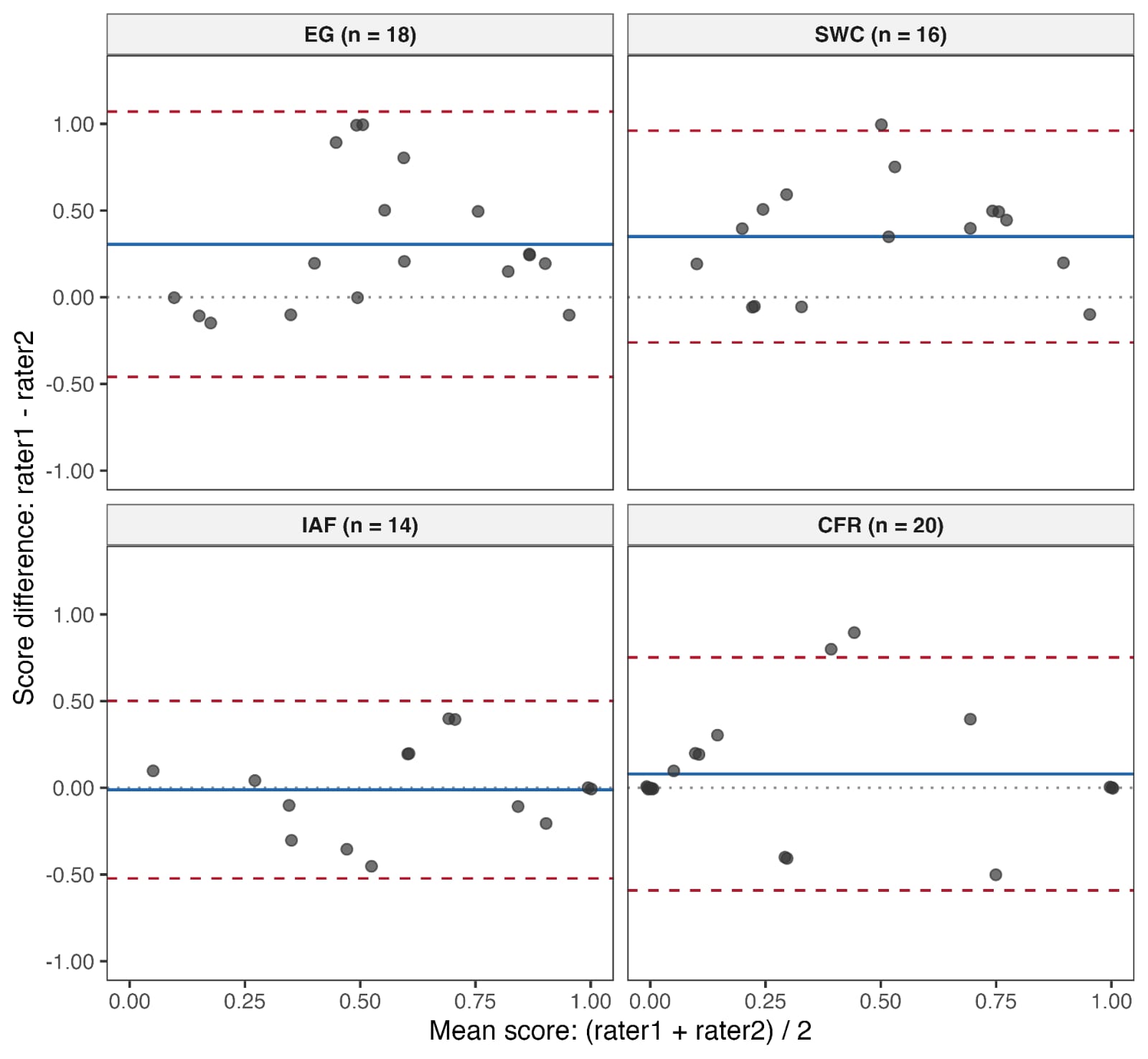}
    \caption{\textbf{Clinician agreement on MedGemma-27B}. Agreement between human judges is seen for IAF. For the other metrics, the first judge more often assigned higher scores than the second judge.}
    \label{fig:supp_ba_clin_medgemma}
  \end{minipage}
\end{figure*}

\paragraph{Bland-Altman analysis.} We measured agreement between the two clinicians, and between each LLM judge and the clinicians' mean. For each answering agent, \cref{tab:supp_ba_gemini,tab:supp_ba_qwen} give the judge's bias (its mean difference from the clinicians' mean) with a 95\% confidence interval, the standard deviation of the differences and the 95\% limits of agreement; \cref{fig:supp_ba_clin_gpt,fig:supp_ba_clin_qwen,fig:supp_ba_clin_medgemma} plot the two clinicians against each other.

Between the clinicians, the first rates higher than the second in 11  of the 12 agent-metric pairs, by at most  35 points (EG on Qwen3.8-27B and SWC on MedGemma-27B).The exception, IAF on MedGemma-27B, shows no systematic difference, although single ratings there still differ by up to 45 points. The plots show that the bias is not a uniform shift. The clinicians agree at the ends of the scale, as on most of GPT-6 Astra's trajectories, which both rate at the top. The bias comes from trajectories with mid-scale means, on which one clinician gives a high rating and the other a low one, differing by up to 100 points. Their limits of agreement are therefore wide: narrowest for GPT-6 Astra and widest for Qwen3.8-27B. 

Against the clinician's mean, both judges score lower on EG, SWC, IAF, and CFR for all three agents. The largest gaps are on GPT-6 Astra (Gemini 2.5 Flash Lite: 32--45 points on all four metrics; Qwen3.5-27B: 66 points on EG), the agent on which the clinicians agree most closely, so these gaps do not reflect clinician disagreement. The direction of the bias is less stable with Gemini 2.5 Flash Lite, which scores higher than the clinicians on ABS for MedGemma-27B and on SCR for Qwen3.8-27B and MedGemma-27B. With Qwen3.5-27B, the bias is negative everywhere except SCR on Qwen3.8-27B. All of these positive biases rest on six or fewer trajectories, and their confidence intervals include zero. Qwen3.5-27B's differences are also less spread: on the four reasoning-quality metrics, its standard deviation is smaller than Gemini 2.5 Flash Lite's for every agent except on EG for GPT-6 Astra.

\subsection{Correlation between judges}
\label{supp:agreement}

\begin{table*}[!tp]
  \centering
  \caption{\textbf{Surgical-reasoning scores under the two model judges}, model by model. Gemini 2.5 Flash Lite: as in \cref{tab:main}. Qwen3.5-27B: the same end-to-end runs. Subscripts: episodes rated for ABS and SCR. Last row: Spearman $\rho$ between the two judges' scores over the 17 models. $^{*}$API models, on the 200-question subset.}
  \label{tab:supp_judges}
  \stab\setlength{\tabcolsep}{4pt}
  \begin{tabular}{@{}l cccccc cccccc@{}}
    \toprule
    & \multicolumn{6}{c}{Gemini 2.5 Flash Lite} & \multicolumn{6}{c@{}}{Qwen3.5-27B} \\
    \cmidrule(lr){2-7}\cmidrule(l){8-13}
    Model & EG & SWC & IAF & CFR & ABS & SCR & EG & SWC & IAF & CFR & ABS & SCR \\
    \midrule
\grp{sProp}{13}{Proprietary}
GPT-6 Astra$^{*}$ & 32.5 & 49.5 & 54.0 & 40.0 & 30.6$_{99}$ & 4.2$_{113}$ & 16.8 & 70.9 & 76.9 & 64.2 & 35.3$_{102}$ & 5.3$_{111}$ \\
Claude-Opus-5.5$^{*}$ & 61.7 & 62.3 & 68.7 & 56.5 & 42.9$_{14}$ & 45.9$_{149}$ & 49.3 & 59.3 & 72.0 & 52.1 & 42.9$_{14}$ & 38.2$_{142}$ \\
Gemini-3.1 Pro$^{*}$ & 53.2 & 50.5 & 57.0 & 35.3 & 32.7$_{13}$ & 57.9$_{162}$ & 37.5 & 44.0 & 62.4 & 33.6 & 11.5$_{13}$ & 61.7$_{157}$ \\
\grp{sOpen}{13}{General open-weight}
Gemma-4-31B & 22.4 & 30.9 & 35.1 & 21.0 & 22.2$_{742}$ & 13.1$_{905}$ & 6.9 & 29.5 & 52.3 & 35.3 & 4.6$_{742}$ & 12.7$_{904}$ \\
Qwen3.8-27B & 24.1 & 30.5 & 33.6 & 22.3 & 26.0$_{1250}$ & 16.3$_{1806}$ & 13.0 & 31.3 & 45.7 & 31.9 & 8.5$_{1254}$ & 12.7$_{1710}$ \\
GLM-4.6V-Flash & 40.1 & 35.9 & 45.5 & 22.7 & 30.8$_{26}$ & 32.3$_{1615}$ & 26.3 & 25.7 & 42.3 & 30.5 & 32.7$_{26}$ & 28.3$_{861}$ \\
InternVL3.5-38B & 12.2 & 25.2 & 25.7 & 13.5 & 25.0$_{217}$ & 0.5$_{220}$ & 1.8 & 30.8 & 44.3 & 30.6 & 4.6$_{218}$ & 0.7$_{220}$ \\
Qwen3.5-9B & 32.6 & 32.8 & 35.6 & 19.9 & 29.5$_{511}$ & 31.2$_{1439}$ & 18.3 & 24.2 & 38.1 & 24.1 & 15.2$_{513}$ & 30.0$_{1265}$ \\
Llama-4-Scout & 8.7 & 18.6 & 17.9 & 9.4 & 25.8$_{779}$ & 8.2$_{1041}$ & 4.0 & 29.1 & 39.9 & 27.3 & 15.7$_{781}$ & 8.2$_{953}$ \\
Mistral-Small-3.2 & 22.3 & 21.4 & 25.9 & 11.0 & 24.7$_{726}$ & 20.9$_{1654}$ & 15.0 & 26.1 & 41.9 & 28.6 & 9.5$_{729}$ & 22.1$_{1374}$ \\
InternVL3.5-8B & 9.9 & 21.3 & 22.4 & 11.4 & 27.9$_{565}$ & 1.4$_{588}$ & 2.4 & 26.1 & 38.8 & 27.7 & 6.5$_{568}$ & 1.1$_{580}$ \\
Gemma-4-E4B & 39.8 & 39.9 & 38.6 & 17.5 & 66.7$_{698}$ & 33.7$_{1829}$ & 36.0 & 28.9 & 43.6 & 17.6 & 55.1$_{698}$ & 35.2$_{1667}$ \\
MiniCPM-V-4.5 & 11.2 & 13.9 & 16.3 & 7.2 & 29.0$_{1115}$ & 8.3$_{1606}$ & 7.0 & 20.7 & 34.7 & 22.3 & 9.4$_{1116}$ & 8.3$_{1457}$ \\
\grp{sMed}{13}{Medical}
Lingshu-7B & 8.1 & 18.6 & 17.4 & 10.3 & 22.9$_{579}$ & 0.3$_{599}$ & 2.7 & 26.5 & 37.9 & 26.7 & 7.0$_{581}$ & 0.1$_{597}$ \\
Lingshu-32B & 9.4 & 20.8 & 21.1 & 9.9 & 20.7$_{340}$ & 1.0$_{360}$ & 5.7 & 31.0 & 38.7 & 26.1 & 9.5$_{341}$ & 0.4$_{347}$ \\
HealthGPT-Pro-27B & 4.0 & 9.2 & 12.5 & 5.9 & 13.6$_{1428}$ & 0.5$_{1446}$ & 2.6 & 24.7 & 39.2 & 23.7 & 6.7$_{1432}$ & 0.4$_{1445}$ \\
MedGemma-27B & 25.7 & 28.1 & 29.8 & 14.0 & 36.8$_{1083}$ & 21.9$_{1809}$ & 15.2 & 21.8 & 32.6 & 20.5 & 19.0$_{1085}$ & 21.8$_{1735}$ \\
\midrule
Spearman $\rho$ between the judges & & & & & & & 0.91 & 0.52 & 0.69 & 0.67 & 0.76 & 0.99 \\
\bottomrule
  \end{tabular}
\end{table*}

\begin{table*}[!tp]
  \centering
  \caption{\textbf{Agreement between judges}, trajectory by trajectory. $\kappa$: quadratic-weighted Cohen's $\kappa$ on ratings rounded to the nearest anchor (0, 0.25, 0.5, 0.75, 1); Same: \% of trajectories given the same anchor; MAE: mean absolute difference (0--100). All: every end-to-end trajectory rated by both model judges (open-weight models on all questions, API models on the subset). Clinician set: the 60 trajectories of \cref{tab:supp_clinician}, with 45--60 pairs per cell for EG, SWC, IAF and CFR, 22--24 for ABS and 10--19 for SCR. G: Gemini 2.5 Flash Lite; Q: Qwen3.5-27B; C: mean of the two clinicians; C$_1$--C$_2$: one clinician against the other. SCR: its judged part. ABS includes episodes without a final answer, which score 0.}
  \label{tab:supp_agreement}
  \stab\setlength{\tabcolsep}{3pt}
  \begin{tabular}{@{}l rccc cccc cccc cccc@{}}
    \toprule
    & \multicolumn{4}{c}{All, G--Q} & \multicolumn{12}{c@{}}{Clinician set} \\
    \cmidrule(lr){2-5}\cmidrule(l){6-17}
    & & & & & \multicolumn{4}{c}{$\kappa$} & \multicolumn{4}{c}{Same (\%)} & \multicolumn{4}{c@{}}{MAE} \\
    \cmidrule(lr){6-9}\cmidrule(lr){10-13}\cmidrule(l){14-17}
    Metric & $n$ & $\kappa$ & Same & MAE & G--Q & G--C & Q--C & C$_1$--C$_2$ & G--Q & G--C & Q--C & C$_1$--C$_2$ & G--Q & G--C & Q--C & C$_1$--C$_2$ \\
    \midrule
    EG & 26,951 & 0.45 & 62.5 & 15.9 & 0.44 & 0.26 & 0.18 & 0.33 & 48.3 & 21.7 & 25.0 & 41.1 & 24.2 & 36.7 & 44.2 & 30.4 \\
    SWC & 25,616 & 0.46 & 54.9 & 22.8 & 0.49 & 0.15 & 0.57 & 0.48 & 43.9 & 30.5 & 43.1 & 47.1 & 28.0 & 40.9 & 26.1 & 26.6 \\
    IAF & 20,229 & 0.33 & 44.6 & 31.5 & 0.57 & 0.28 & 0.60 & 0.50 & 51.0 & 33.3 & 46.0 & 55.6 & 25.0 & 39.8 & 24.4 & 20.4 \\
    CFR & 27,220 & 0.51 & 74.3 & 17.7 & 0.65 & 0.59 & 0.91 & 0.63 & 71.7 & 50.0 & 68.3 & 55.0 & 18.8 & 25.5 & 12.0 & 23.2 \\
    ABS & 10,183 & 0.29 & 64.5 & 24.5 & 0.11 & 0.27 & 0.57 & 0.50 & 45.8 & 25.0 & 29.2 & 36.4 & 35.4 & 35.7 & 26.1 & 24.8 \\
    SCR & 3,057 & 0.25 & 59.8 & 25.1 & 0.22 & 0.12 & 0.70 & 0.03 & 42.9 & 36.8 & 42.9 & 40.0 & 25.4 & 33.8 & 15.5 & 39.5 \\
    \bottomrule
  \end{tabular}
\end{table*}

\begin{table*}[!tp]
  \centering
  \caption{\textbf{Surgical-reasoning scores on the clinician set} under the three judges: 20 questions per agent, stratified by source. Clinician: mean of the two clinicians' ratings of each trajectory. SCR: its judged part, the part the clinicians rated. Subscripts: trajectories scored for ABS and SCR; --: no trajectory to score.}
  \label{tab:supp_clinician}
  \stab\setlength{\tabcolsep}{3.2pt}
  \begin{tabular}{@{}l cccccc cccccc cccccc@{}}
    \toprule
    & \multicolumn{6}{c}{Gemini 2.5 Flash Lite} & \multicolumn{6}{c}{Qwen3.5-27B} & \multicolumn{6}{c@{}}{Clinician} \\
    \cmidrule(lr){2-7}\cmidrule(lr){8-13}\cmidrule(l){14-19}
    Model & EG & SWC & IAF & CFR & ABS & SCR & EG & SWC & IAF & CFR & ABS & SCR & EG & SWC & IAF & CFR & ABS & SCR \\
    \midrule
GPT-6 Astra$^{*}$ & 41.3 & 56.3 & 55.6 & 46.3 & 43.8$_{8}$ & -- & 21.3 & 81.8 & 76.5 & 77.5 & 43.8$_{8}$ & -- & 83.9 & 95.5 & 92.4 & 83.4 & 73.4$_{8}$ & -- \\
MedGemma-27B & 33.8 & 32.5 & 41.3 & 26.3 & 41.7$_{6}$ & 26.9$_{13}$ & 26.3 & 25.8 & 34.7 & 25.0 & 16.7$_{6}$ & 22.2$_{9}$ & 56.8 & 54.3 & 66.4 & 31.5 & 31.7$_{6}$ & 40.2$_{12}$ \\
Qwen3.8-27B & 30.0 & 38.2 & 35.5 & 31.3 & 35.0$_{10}$ & 35.7$_{7}$ & 22.0 & 27.0 & 39.4 & 30.0 & 15.0$_{10}$ & 21.0$_{5}$ & 52.1 & 52.4 & 67.0 & 41.8 & 37.0$_{10}$ & 38.8$_{8}$ \\
\bottomrule
  \end{tabular}
\end{table*}

\paragraph{The two LLM judges.} \Cref{tab:supp_judges} repeats the reasoning columns of \cref{tab:main} with the second judge. Over the 17 models, the two judges' scores have a Spearman correlation of 0.52--0.99 across the six metrics ($p < 0.05$ for each). Rating by rating (\cref{tab:supp_agreement}: quadratic-weighted Cohen's $\kappa$, the share of trajectories given the same anchor and the mean absolute difference), they agree moderately on EG, SWC and CFR ($\kappa = 0.45$--$0.51$; the same anchor on 54.9--74.3\% of 25,616--27,220 trajectories) and fairly on IAF, ABS and SCR ($\kappa = 0.25$--$0.33$).

\paragraph{The clinicians.} \Cref{tab:supp_clinician} gives the scores of all three judges on the clinician set. The two clinicians agree with each other at $\kappa = 0.33$--$0.63$ on EG, SWC, IAF, CFR and ABS. Qwen3.5-27B agrees with their mean more closely than Gemini 2.5 Flash Lite on every metric except EG: $\kappa = 0.57$--$0.91$ against 0.15--0.59 on SWC, IAF, CFR and ABS. EG is the least reliable metric: the clinicians agree at only $\kappa = 0.33$, and the judges agree with them at 0.26 (Gemini 2.5 Flash Lite) and 0.18 (Qwen3.5-27B). SCR agreement rests on 10--19 trajectories, and the clinicians barely agree on it ($\kappa = 0.03$), so it is not reliable. On the four reasoning-quality metrics, the clinicians rate all three agents higher than either judge. All three judges put GPT-6 Astra first on SWC, IAF and CFR; on EG, the clinicians and Gemini 2.5 Flash Lite do too, while Qwen3.5-27B ranks it last.

\paragraph{Behaviour metrics.} ABS and SCR, the behaviour metrics of \cref{tab:main}, rest on few episodes for some models. With $n$ episodes, a mean of 0--100 ratings has a conservative 95\% half-width of $1.96\cdot 50/\sqrt{n}$, the normal approximation with the largest variance such ratings allow. It is $\pm$26.2, $\pm$27.2 and $\pm$19.2 points for the ABS of Claude-Opus-5.5 ($n=14$), Gemini-3.1 Pro ($n=13$) and GLM-4.6V-Flash ($n=26$), which should not be ranked against the others, and at most $\pm$9.8 for every other ABS and SCR score.

\subsection{Alternative investigation paths}
\label{supp:relaxed}

Process-level matching compares each call with one minimal reference, so an agent that searches a wider window before zooming in is marked wrong even when a clinician would accept the call. \Cref{tab:supp_relaxed} re-scores the process-level runs with two other window tests and matches every other argument as before. Contains accepts any predicted window that contains the reference window, however wide, but rejects tighter windows that Strict accepts; it falls below Strict for six of the seven models, so wider searches that cover the evidence explain little of the low Arg. Overlap accepts any shared time and raises Arg.\ by at most 8.1 points (GLM-4.6V-Flash, 4.2 to 12.3), to at most 15.1\%: low Arg.\ is not an artefact of the IoU threshold.

\begin{table}[!htbp]
  \centering
  \caption{\textbf{Argument accuracy under other window tests}, process level. Strict: IoU\,$\geq$\,0.5, as in \cref{tab:main}. Contains: the predicted window contains the reference window. Overlap: the two windows share any time. All other arguments are matched as in \cref{tab:main}. API models: the 776 reference tool steps of the subset; others: all 7,293.}
  \label{tab:supp_relaxed}
  \stab\setlength{\tabcolsep}{8pt}
  \begin{tabular}{@{}lccc@{}}
    \toprule
    Model & Strict & Contains & Overlap \\
    \midrule
\grp{sProp}{4}{Proprietary}
GPT-6 Astra$^{*}$ & 3.9 & 2.4 & 5.3 \\
Claude-Opus-5.5$^{*}$ & 12.1 & 10.6 & 15.1 \\
Gemini-3.1 Pro$^{*}$ & 9.2 & 8.4 & 13.7 \\
\grp{sOpen}{4}{General open-weight}
Gemma-4-31B & 3.6 & 3.1 & 5.5 \\
Qwen3.8-27B & 7.7 & 6.7 & 10.9 \\
GLM-4.6V-Flash & 4.2 & 5.8 & 12.3 \\
Mistral-Small-3.2 & 6.6 & 5.2 & 11.4 \\
\bottomrule
  \end{tabular}
\end{table}

\section{Additional results}
\label{supp:experiments}

\subsection{The 200-question subset}
\label{supp:subset}

\begin{table*}[!tp]
  \centering
  \caption{\textbf{Main results on the 200-question subset} for all 17 models, as in \cref{tab:main} and with the same judge, Gemini 2.5 Flash Lite. The API rows are those of \cref{tab:main}; the open-weight rows re-score the official runs on the subset. Subscripts: episodes rated for ABS and SCR.}
  \label{tab:supp_subset_main}
  \stab\setlength{\tabcolsep}{3.4pt}
  \begin{tabular}{@{}l cccc cccccc ccccc@{}}
    \toprule
    & \multicolumn{4}{c}{Process level} & \multicolumn{6}{c}{Surgical reasoning} & \multicolumn{5}{c@{}}{End to end} \\
    \cmidrule(lr){2-5}\cmidrule(lr){6-11}\cmidrule(l){12-16}
    Model & Inst. & Tool. & Arg. & Summ. & EG & SWC & IAF & CFR & ABS & SCR & T. & P. & S. & M. & Ans Acc \\
    \midrule
\grp{sProp}{16}{Proprietary}
GPT-6 Astra$^{*}$ & 23.7 & 10.6 & 3.9 & 47.5 & 32.5 & 49.5 & 54.0 & 40.0 & 30.6$_{99}$ & 4.2$_{113}$ & 46.9 & 20.0 & 0.0 & 0.0 & 46.0 \\
Claude-Opus-5.5$^{*}$ & 55.7 & 28.2 & 12.1 & 70.0 & 61.7 & 62.3 & 68.7 & 56.5 & 42.9$_{14}$ & 45.9$_{149}$ & 63.3 & 50.6 & 19.8 & 16.1 & 44.5 \\
Gemini-3.1 Pro$^{*}$ & 58.2 & 26.4 & 9.2 & 49.5 & 53.2 & 50.5 & 57.0 & 35.3 & 32.7$_{13}$ & 57.9$_{162}$ & 55.8 & 51.7 & 13.7 & 35.4 & 24.0 \\
\grp{sOpen}{16}{General open-weight}
Gemma-4-31B & 36.6 & 10.7 & 2.6 & 72.5 & 20.9 & 29.5 & 32.6 & 22.6 & 16.9$_{80}$ & 11.2$_{94}$ & 16.5 & 29.6 & 12.8 & 40.0 & 31.0 \\
Qwen3.8-27B & 64.9 & 29.9 & 6.6 & 73.5 & 19.8 & 27.5 & 28.7 & 19.4 & 29.8$_{136}$ & 14.6$_{191}$ & 46.2 & 36.7 & 10.1 & 29.5 & 27.0 \\
GLM-4.6V-Flash & 56.7 & 27.7 & 4.1 & 67.5 & 39.4 & 36.2 & 44.8 & 26.1 & 50.0$_{2}$ & 35.9$_{170}$ & 61.0 & 20.1 & 16.9 & 38.3 & 30.5 \\
InternVL3.5-38B & 34.6 & 5.9 & 0.9 & 65.0 & 12.2 & 21.7 & 20.6 & 11.9 & 22.5$_{30}$ & 0.0$_{30}$ & 8.3 & 10.9 & 2.2 & 16.9 & 28.0 \\
Qwen3.5-9B & 38.9 & 15.2 & 2.1 & 69.5 & 30.4 & 31.1 & 34.2 & 16.7 & 20.5$_{56}$ & 31.2$_{156}$ & 38.4 & 37.2 & 15.4 & 42.5 & 17.5 \\
Llama-4-Scout & 30.4 & 3.5 & 0.3 & 62.0 & 8.9 & 17.4 & 17.6 & 8.0 & 21.0$_{88}$ & 7.8$_{119}$ & 7.3 & 5.5 & 10.8 & 10.2 & 21.0 \\
Mistral-Small-3.2 & 63.2 & 33.5 & 6.4 & 44.0 & 23.6 & 21.6 & 26.7 & 9.6 & 18.3$_{63}$ & 23.8$_{175}$ & 38.2 & 13.6 & 23.4 & 46.7 & 19.5 \\
InternVL3.5-8B & 27.6 & 6.2 & 0.5 & 60.5 & 9.8 & 18.8 & 19.4 & 11.0 & 22.9$_{70}$ & 0.0$_{70}$ & 18.7 & 8.9 & 4.4 & 0.0 & 22.5 \\
Gemma-4-E4B & 35.5 & 28.1 & 3.4 & 25.5 & 38.7 & 37.1 & 39.0 & 17.2 & 71.8$_{77}$ & 30.4$_{190}$ & 52.6 & 42.4 & 16.0 & 29.3 & 16.5 \\
MiniCPM-V-4.5 & 40.8 & 11.6 & 2.4 & 58.0 & 10.9 & 13.1 & 16.9 & 5.4 & 26.3$_{118}$ & 5.4$_{169}$ & 27.0 & 16.6 & 8.7 & 10.5 & 17.0 \\
\grp{sMed}{16}{Medical}
Lingshu-7B & 38.0 & 12.4 & 0.9 & 42.0 & 9.1 & 19.0 & 17.6 & 11.1 & 22.1$_{52}$ & 2.0$_{55}$ & 6.1 & 4.1 & 0.0 & 14.3 & 27.0 \\
Lingshu-32B & 32.4 & 13.1 & 1.7 & 44.5 & 9.8 & 18.3 & 22.9 & 12.4 & 18.2$_{33}$ & 0.0$_{34}$ & 10.5 & 0.0 & 2.2 & 3.7 & 25.0 \\
HealthGPT-Pro-27B & 35.2 & 14.8 & 1.3 & 62.0 & 4.8 & 10.2 & 12.4 & 7.8 & 13.3$_{147}$ & 0.2$_{148}$ & 23.8 & 26.0 & 9.2 & 24.5 & 22.5 \\
MedGemma-27B & 61.3 & 27.4 & 4.3 & 53.0 & 28.0 & 28.2 & 30.4 & 14.5 & 47.1$_{104}$ & 26.2$_{194}$ & 43.6 & 22.8 & 7.7 & 26.2 & 21.5 \\
\bottomrule
  \end{tabular}
\end{table*}

\begin{figure}[!htbp]
  \centering
  \includegraphics[width=\linewidth]{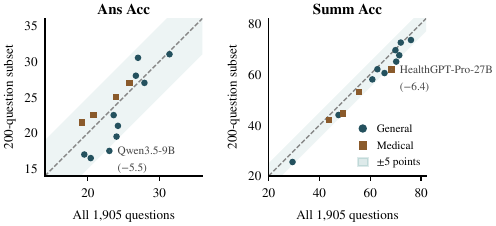}
  \caption{\textbf{The 200-question subset is representative.} Each open-weight model on the subset ($y$) against all 1,905 questions ($x$). Dashed: equality; band: $\pm$5 points; the largest gap in each panel is labeled.}
  \label{fig:supp_subset}
\end{figure}

The subset was drawn with largest-remainder quotas over question source and answer type (seed 0): 62 situation-awareness, 36 intraoperative-event, 84 temporal and 18 surgical-technique questions. Re-scored on it, each open-weight model's Ans Acc moves by at most 5.5 points (Qwen3.5-9B) and its Summ Acc by at most 6.4 (HealthGPT-Pro-27B), and subset and full-set Ans Acc have a Spearman correlation of 0.80 (\cref{fig:supp_subset}). API and open-weight models can therefore be compared on the subset. \Cref{tab:supp_subset_main} repeats \cref{tab:main} for all 17 models on the same 200 questions, with the same judge.

A score on 200 questions has a 95\% Wilson interval of at most $\pm$6.9 points: GPT-6 Astra 46.0 [39.2, 52.9], Claude-Opus-5.5 44.5 [37.8, 51.4], Gemini-3.1 Pro 24.0 [18.6, 30.4]. GPT-6 Astra and Claude-Opus-5.5 differ by 3 right answers, so McNemar's exact test gives $p \geq 0.25$ whichever questions they disagree on; Gemini-3.1 Pro trails GPT-6 Astra by 44, which gives $p < 0.001$ for any pattern of disagreement.

\subsection{Baselines without tools}
\label{supp:notool}

\Cref{tab:supp_notool} extends \cref{tab:notool} of the main paper. Blind runs give only the question, video-only runs the question and the agent's 32 frames, each in a single request without tools that asks for an answer in one or two sentences and a best guess when unsure. Tools add 1.5--6.5 points for every other model in the table, most for Lingshu-32B (6.5) and Gemma-4-31B (5.0), while GPT-6 Astra answers slightly better from the frames alone (47.0 vs.\ 46.0). The same tools could help far more: with the verified evidence, Claude-Opus-5.5 answers 70.0\% (\cref{supp:answer_step}).

\begin{table}[!htbp]
  \centering
  \caption{\textbf{No-tool baselines} on the 200-question subset (Ans Acc). Blind: the question only. Video only: the question and the 32 frames, without tools. Agent: end-to-end with tools.}
  \label{tab:supp_notool}
  \stab\setlength{\tabcolsep}{7pt}
  \begin{tabular}{@{}lccc@{}}
    \toprule
    Model & Blind & Video only & Agent \\
    \midrule
\grp{sProp}{4}{Proprietary}
GPT-6 Astra & 24.0 & 47.0 & 46.0 \\
Claude-Opus-5.5 & 23.5 & 42.0 & 44.5 \\
\grp{sOpen}{4}{General open-weight}
Gemma-4-31B & 10.0 & 26.0 & 31.0 \\
Qwen3.8-27B & 13.5 & 23.0 & 27.0 \\
InternVL3.5-8B & 19.5 & 19.0 & 22.5 \\
Gemma-4-E4B & 9.0 & 15.0 & 16.5 \\
\grp{sMed}{4}{Medical}
Lingshu-7B & 13.0 & 24.0 & 27.0 \\
Lingshu-32B & 22.0 & 18.5 & 25.0 \\
MedGemma-27B & 8.0 & 18.0 & 21.5 \\
\midrule
Answer prior & \multicolumn{3}{c}{31.5 \enskip(all 1,905 questions: 34.5)} \\
\bottomrule
  \end{tabular}
\end{table}

The answer prior needs neither a model nor the video: each question receives the most frequent reference answer among the other questions of its template (leave-one-out). It scores 31.5\% on the subset and 34.5\% on all questions, unevenly: 48.7\% on situation-awareness clips and 51.2\% on intraoperative events, whose references recur across questions, against 21.5\% on temporal and 12.9\% on surgical-technique questions. End to end, no open-weight agent exceeds it (19.2--31.4\%); with the verified evidence, every open-weight model except Gemma-4-E4B does (43.7--76.0\%). Finding the evidence, not reading it, separates the agents from the prior. The dashed lines in \cref{fig:supp_by_source,fig:supp_precision} mark it.

\subsection{Finding versus reading the evidence}
\label{supp:source}\label{supp:answer_step}

\begin{figure*}[!tp]
  \centering
  \includegraphics[width=\linewidth]{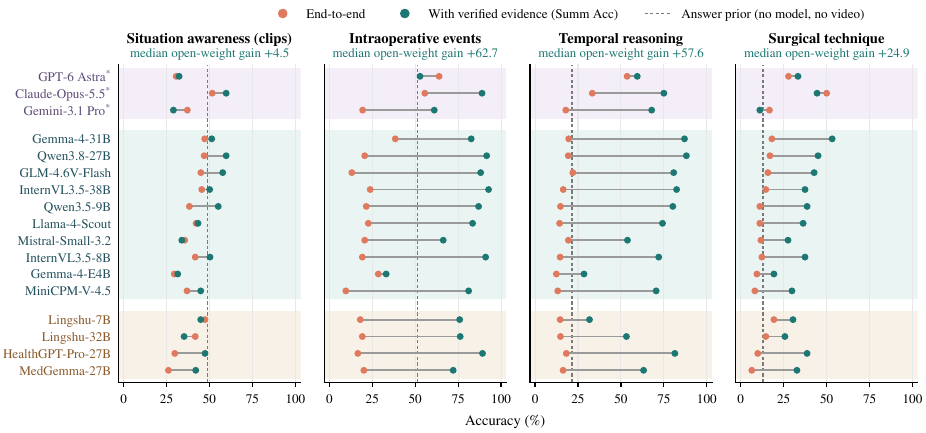}
  \caption{\textbf{Accuracy by question source}, end to end and with the verified evidence (Summ Acc). Dashed: answer prior on all questions (\cref{supp:notool}). Surgical-technique questions were drafted by GPT-6 Astra and verified by clinicians. API subset: 62 / 36 / 84 / 18 questions.}
  \label{fig:supp_by_source}
\end{figure*}

\paragraph{By question source.} With the verified evidence (\cref{fig:supp_by_source}), the median open-weight model gains 62.7 points on intraoperative events, 57.6 on temporal and 24.9 on surgical-technique questions, but only 4.5 on situation-awareness clips, whose 22--50\,s the 32 input frames already cover.

\paragraph{No advantage on self-drafted questions.} GPT-6 Astra drafted the surgical-technique questions and the initial trajectories; if it profited from its drafts, it would do best on these questions. It does worst: 27.8\% (5 of 18) end to end, against 50.0\% for Claude-Opus-5.5 and 30.6--63.9\% on its three other sources. Its lead over Claude-Opus-5.5 comes from intraoperative events (63.9\% vs.\ 55.6\%) and temporal questions (53.6\% vs.\ 33.3\%), although it calls no tool on 45.2\% of the temporal ones. Agents never see the drafts, and in process-level mode, which shows the verified history, GPT-6 Astra has the lowest instruction alignment of all models (23.7).

\paragraph{Where the answer comes from.} Summ Acc and Ans Acc use the same scorer and differ only in where the answer comes from (\cref{tab:supp_answer_step}). At the answer step of process-level mode, six models give a final answer on fewer than 75\% of questions, calling another tool or emitting a malformed step instead: Gemma-4-E4B (51.6\%), GPT-6 Astra (62.5\%), Gemini-3.1 Pro (67.0\%), Mistral-Small-3.2 (71.2\%), Lingshu-7B (74.4\%) and Lingshu-32B (74.5\%). Their Summ Acc understates how well they read the evidence, which explains GPT-6 Astra's small gain from the verified history (47.5\% vs.\ 46.0\%). The two modes also differ question by question: on the same 200 questions, GPT-6 Astra is right only with the verified evidence on 41 and only end to end on 38. For open-weight models the gap is large: 10 of the 14 gain 36.3--48.1 points.

\begin{table}[!htbp]
  \centering
  \caption{\textbf{Where the answer comes from.} Summ Acc and Ans Acc use the same scorer and differ only in the source of the answer. Answered: \% of questions with a final answer. Gap: Summ\,$-$\,Ans, computed before rounding.}
  \label{tab:supp_answer_step}
  \stab\setlength{\tabcolsep}{3.8pt}
  \begin{tabular}{@{}lccccc@{}}
    \toprule
    & \multicolumn{2}{c}{Step by step} & \multicolumn{2}{c}{End to end} & \\
    \cmidrule(lr){2-3}\cmidrule(lr){4-5}
    Model & Answered & Summ & Answered & Ans & Gap \\
    \midrule
\grp{sProp}{6}{Proprietary}
GPT-6 Astra$^{*}$ & 62.5 & 47.5 & 100.0 & 46.0 & 1.5 \\
Claude-Opus-5.5$^{*}$ & 88.5 & 70.0 & 96.0 & 44.5 & 25.5 \\
Gemini-3.1 Pro$^{*}$ & 67.0 & 49.5 & 76.0 & 24.0 & 25.5 \\
\grp{sOpen}{6}{General open-weight}
Gemma-4-31B & 91.8 & 72.0 & 99.6 & 31.4 & 40.6 \\
Qwen3.8-27B & 99.4 & 76.0 & 93.4 & 27.9 & 48.1 \\
GLM-4.6V-Flash & 100.0 & 71.4 & 95.5 & 27.0 & 44.5 \\
InternVL3.5-38B & 100.0 & 70.2 & 99.8 & 26.7 & 43.5 \\
Qwen3.5-9B & 96.4 & 69.9 & 92.1 & 23.0 & 46.9 \\
Llama-4-Scout & 96.1 & 62.8 & 98.4 & 24.2 & 38.6 \\
Mistral-Small-3.2 & 71.2 & 47.5 & 92.9 & 24.0 & 23.5 \\
InternVL3.5-8B & 99.9 & 65.6 & 99.7 & 23.6 & 41.9 \\
Gemma-4-E4B & 51.6 & 29.4 & 99.7 & 20.4 & 9.1 \\
MiniCPM-V-4.5 & 98.3 & 60.8 & 93.7 & 19.5 & 41.3 \\
\grp{sMed}{6}{Medical}
Lingshu-7B & 74.4 & 43.7 & 96.0 & 25.8 & 17.8 \\
Lingshu-32B & 74.5 & 49.3 & 95.0 & 23.9 & 25.4 \\
HealthGPT-Pro-27B & 97.4 & 68.4 & 78.2 & 20.8 & 47.6 \\
MedGemma-27B & 86.6 & 55.5 & 85.0 & 19.2 & 36.3 \\
\bottomrule
  \end{tabular}
\end{table}


\paragraph{Video length and temporal precision.} Pooled over the open-weight models, end-to-end accuracy is 39.6\% on capsulorhexis clips and 18.8 / 17.5 / 12.5 / 16.2\% on full procedures of $<$5, 5--10, 10--15 and $\geq$15\,min; over full procedures it falls only weakly with length (Spearman $\rho = -0.044$, $p = 2.3\times10^{-9}$, 18,368 model--question pairs). With the verified evidence the order reverses, 46.2\% on clips against 70.8 / 67.4 / 58.9 / 57.9\% on full procedures: clip questions are mostly open-ended and scored by entailment, whereas full-procedure questions become easy once the moment is found.

\begin{figure}[!htbp]
  \centering
  \includegraphics[width=\linewidth]{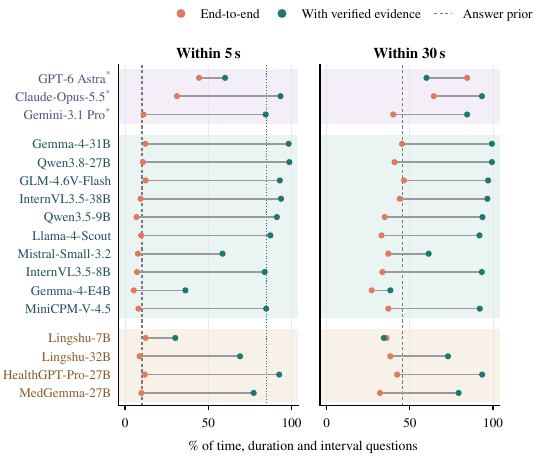}
  \caption{\textbf{Temporal precision per model}: share of the 439 time, duration and interval questions (45 for API models) answered within 5\,s and 30\,s; an interval counts when both ends fall within the tolerance. Dotted: 85\%; dashed: answer prior.}
  \label{fig:supp_precision}
\end{figure}

On time, duration and interval questions (\cref{fig:supp_precision}), open-weight agents place 5.2--12.3\% of their answers within 5\,s end to end, close to the answer prior (10.0\%); with the verified evidence, seven of the 14 exceed 85\%. Of the two API models that answer temporal questions best end to end, Claude-Opus-5.5 calls tools on 82.1\% of them, whereas GPT-6 Astra calls none on 45.2\% and may rely on the timestamps of its 32 input frames.

\subsection{Grounding and cost}
\label{supp:evidence}

\begin{table*}[!tp]
  \centering
  \caption{\textbf{Tool evidence, accuracy and cost}, end to end. A call is successful if it raised no error and returned a non-empty output. With / without: Ans Acc on episodes with and without at least one successful call ($n$ in parentheses); the split is not causal, since models call tools more often on harder questions.}
  \label{tab:supp_evidence}
  \stab\setlength{\tabcolsep}{8pt}
  \begin{tabular}{@{}lccccccc@{}}
    \toprule
    & \multicolumn{2}{c}{Calls per question} & \multicolumn{2}{c}{Failure (\%)} & \multicolumn{2}{c}{Ans Acc} & \\
    \cmidrule(lr){2-3}\cmidrule(lr){4-5}\cmidrule(lr){6-7}
    Model & All & Successful & \hc{Calls\\failed} & \hc{No successful\\call} & With & Without & \hc{Calls per\\right answer} \\
    \midrule
\grp{sProp}{8}{Proprietary}
GPT-6 Astra$^{*}$ & 0.49 & 0.17 & 65.7 & 93.5 & 46.2 \cnt{13} & 46.0 \cnt{187} & 1.1 \\
Claude-Opus-5.5$^{*}$ & 2.81 & 2.73 & 3.0 & 32.5 & 43.0 \cnt{135} & 47.7 \cnt{65} & 6.3 \\
Gemini-3.1 Pro$^{*}$ & 4.38 & 4.10 & 6.3 & 25.0 & 22.7 \cnt{150} & 28.0 \cnt{50} & 18.2 \\
\grp{sOpen}{8}{General open-weight}
Gemma-4-31B & 0.71 & 0.15 & 79.5 & 91.5 & 34.6 \cnt{162} & 31.2 \cnt{1,743} & 2.3 \\
Qwen3.8-27B & 3.87 & 1.60 & 58.7 & 69.1 & 32.7 \cnt{588} & 25.8 \cnt{1,317} & 13.9 \\
GLM-4.6V-Flash & 2.22 & 1.92 & 13.8 & 1.9 & 26.8 \cnt{1,869} & 36.1 \cnt{36} & 8.2 \\
InternVL3.5-38B & 0.15 & 0.00 & 98.6 & 99.9 & 50.0 \cnt{2} & 26.6 \cnt{1,903} & 0.6 \\
Qwen3.5-9B & 3.28 & 1.73 & 47.3 & 49.9 & 21.6 \cnt{955} & 24.4 \cnt{950} & 14.3 \\
Llama-4-Scout & 1.10 & 0.37 & 66.2 & 84.7 & 24.3 \cnt{292} & 24.2 \cnt{1,613} & 4.5 \\
Mistral-Small-3.2 & 3.34 & 1.39 & 58.3 & 47.8 & 21.6 \cnt{995} & 26.6 \cnt{910} & 13.9 \\
InternVL3.5-8B & 0.52 & 0.03 & 95.1 & 98.8 & 27.3 \cnt{22} & 23.6 \cnt{1,883} & 2.2 \\
Gemma-4-E4B & 3.09 & 1.19 & 61.5 & 38.9 & 23.4 \cnt{1,164} & 15.7 \cnt{741} & 15.1 \\
MiniCPM-V-4.5 & 1.48 & 0.53 & 64.3 & 71.5 & 17.5 \cnt{543} & 20.3 \cnt{1,362} & 7.6 \\
\grp{sMed}{8}{Medical}
Lingshu-7B & 0.73 & 0.01 & 98.5 & 99.1 & 11.1 \cnt{18} & 26.0 \cnt{1,887} & 2.8 \\
Lingshu-32B & 0.31 & 0.01 & 95.6 & 98.7 & 16.7 \cnt{24} & 24.0 \cnt{1,881} & 1.3 \\
HealthGPT-Pro-27B & 2.97 & 0.02 & 99.4 & 99.3 & 28.6 \cnt{14} & 20.7 \cnt{1,891} & 14.3 \\
MedGemma-27B & 2.85 & 1.16 & 59.2 & 61.4 & 22.0 \cnt{735} & 17.4 \cnt{1,170} & 14.9 \\
\bottomrule
  \end{tabular}
\end{table*}

\begin{figure*}[!tp]
  \centering
  \includegraphics[width=\linewidth]{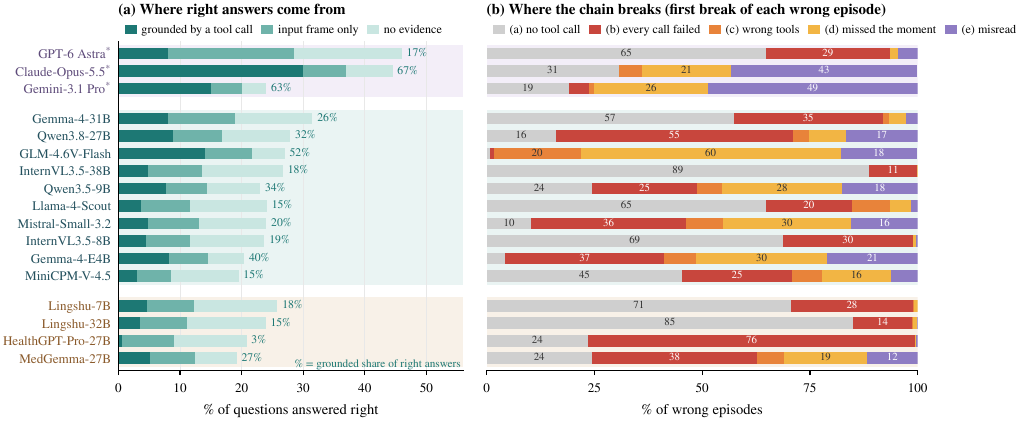}
  \caption{\textbf{Grounding and failure for all 17 models} (end to end; colors as in Fig.~5 of the main paper). (a) Right answers as \% of questions, split by whether a localized successful call covered the evidence window (judge EG\,$\geq$\,0.5 on clips), only an input frame fell in it, or neither; the number is the grounded share of right answers. (b) First break of each wrong episode, checked in order (a)--(e).}
  \label{fig:supp_anatomy}
\end{figure*}

\Cref{tab:supp_evidence} relates the evidence each model obtains to its accuracy and cost. Five open-weight models obtain a tool output on fewer than 2\% of questions (both InternVL3.5 and both Lingshu models, and HealthGPT-Pro-27B), yet score 20.8--26.7\%. Across the 14 open-weight models, successful calls per question do not predict accuracy (Spearman $\rho = -0.05$, $p = 0.88$), and within a model, episodes with a successful call are not reliably more accurate; for Claude-Opus-5.5 they are less accurate (43.0\% vs.\ 47.7\%). A right answer costs Gemini-3.1 Pro 18.2 calls and 369k tokens, Claude-Opus-5.5 6.3 calls and 173k tokens, and GPT-6 Astra 1.1 calls and 147k tokens.

\Cref{fig:supp_anatomy} extends Fig.~5 of the main paper to all 17 models (definitions in \cref{supp:scoring}). Pooled over models, 25.0\% of right answers are grounded. On full procedures, only 1.4\% of GPT-6 Astra's right answers are grounded, against 50.9\% of Claude-Opus-5.5's. Pooled over the open-weight models, wrong episodes first break at (a) 41.4\%, (b) 31.0\%, (c) 5.0\%, (d) 14.6\% and (e) 8.0\%: 72.4\% end before any tool output arrives, whereas the API models mostly miss the moment or misread the evidence.

\subsection{Tool use and failures}
\label{supp:chain}

\begin{table*}[!tp]
  \centering
  \caption{\textbf{Failed calls and episode behaviour}, end to end. Invalid args: share of failed calls with invalid JSON arguments (the rest are unparseable replies). Self-written: share of failed calls whose raw text contains a tool response written by the model itself, shaded above 80\%. Repeated: calls identical to the call just before. Nonexistent: \% of calls to tool names outside the suite.}
  \label{tab:supp_behaviour}
  \stab\setlength{\tabcolsep}{7pt}
  \begin{tabular}{@{}lccccccccc@{}}
    \toprule
    & \multicolumn{3}{c}{Failed calls} & \multicolumn{3}{c}{Episodes (\% of questions)} & \multicolumn{2}{c}{Calls} & \\
    \cmidrule(lr){2-4}\cmidrule(lr){5-7}\cmidrule(lr){8-9}
    Model & $n$ & \hc{Invalid\\args (\%)} & \hc{Self-\\written (\%)} & No call & \hc{No final\\answer} & \hc{Turn\\limit} & Repeated & \hc{Nonexist-\\ent (\%)} & \hc{Turns\\per q} \\
    \midrule
\grp{sProp}{10}{Proprietary}
GPT-6 Astra$^{*}$ & 65 & 100 & 0.0 & 64.5 & 0.0 & 0.0 & 0 & 0 & 3.40 \\
Claude-Opus-5.5$^{*}$ & 17 & 18 & 88.2 & 32.5 & 4.0 & 0.0 & 0 & 0 & 8.64 \\
Gemini-3.1 Pro$^{*}$ & 55 & 67 & 41.8 & 19.5 & 24.0 & 6.0 & 0 & 0 & 10.76 \\
\grp{sOpen}{10}{General open-weight}
Gemma-4-31B & 1,083 & 92 & \cellcolor{sHot}94.9 & 53.2 & 0.4 & 0.0 & 3 & 0 & 3.51 \\
Qwen3.8-27B & 4,334 & 96 & \cellcolor{sHot}96.0 & 17.9 & 6.6 & 2.4 & 366 & 1 & 9.80 \\
GLM-4.6V-Flash & 585 & 19 & 71.3 & 0.7 & 4.5 & 2.2 & 316 & 0 & 6.58 \\
InternVL3.5-38B & 279 & 99 & \cellcolor{sHot}85.3 & 88.5 & 0.2 & 0.0 & 6 & 1 & 2.29 \\
Qwen3.5-9B & 2,961 & 94 & 18.1 & 24.3 & 7.9 & 1.7 & 604 & 1 & 9.16 \\
Llama-4-Scout & 1,388 & 69 & \cellcolor{sHot}80.7 & 64.7 & 1.6 & 0.5 & 398 & 11 & 5.53 \\
Mistral-Small-3.2 & 3,708 & 56 & 6.2 & 10.1 & 7.1 & 1.8 & 469 & 1 & 9.38 \\
InternVL3.5-8B & 942 & 98 & \cellcolor{sHot}85.5 & 69.6 & 0.3 & 0.1 & 235 & 1 & 3.08 \\
Gemma-4-E4B & 3,617 & 78 & 6.9 & 3.8 & 0.3 & 0.2 & 151 & 13 & 8.87 \\
MiniCPM-V-4.5 & 1,810 & 69 & 45.2 & 46.2 & 6.6 & 1.0 & 408 & 10 & 7.27 \\
\grp{sMed}{10}{Medical}
Lingshu-7B & 1,373 & 94 & 40.7 & 73.5 & 4.0 & 0.2 & 326 & 5 & 3.92 \\
Lingshu-32B & 559 & 97 & \cellcolor{sHot}92.3 & 86.9 & 5.0 & 0.1 & 251 & 2 & 3.19 \\
HealthGPT-Pro-27B & 5,632 & 100 & \cellcolor{sHot}98.2 & 25.5 & 21.8 & 1.4 & 3,493 & 0 & 9.02 \\
MedGemma-27B & 3,215 & 68 & 34.7 & 23.5 & 15.0 & 1.0 & 738 & 18 & 10.89 \\
\bottomrule
  \end{tabular}
\end{table*}

\begin{figure*}[!tp]
  \centering
  \includegraphics[width=\linewidth]{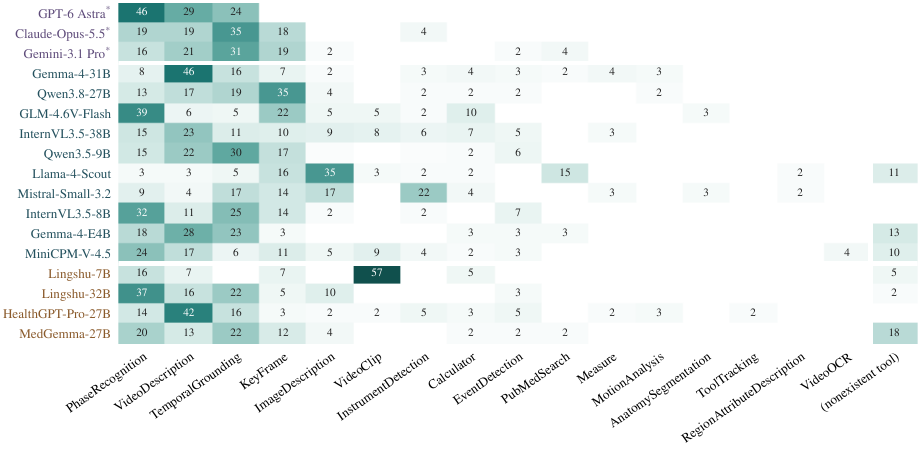}
  \caption{\textbf{Which tools each agent calls}, as \% of its end-to-end calls. Tools that no model uses for at least 2\% of its calls are omitted, and cells below 2\% are blank. ``(nonexistent tool)'' counts calls to names outside the suite.}
  \label{fig:supp_tools}
\end{figure*}

\paragraph{Failed calls.} No tool returned an execution error in any run: every failed call is a reply the harness could not parse or a call with invalid JSON arguments (\cref{tab:supp_behaviour}). A frequent cause is a tool response that the model writes itself (\texttt{Response:\,\ldots}) right after its call, which breaks the call. In seven open-weight models, more than 80\% of failed calls contain such a response (shaded), while Claude-Opus-5.5 and Gemini-3.1 Pro fail only 17 and 55 calls in total. Cutting each of their failed replies at the first \texttt{Response:} and parsing it again lowers their share of failed calls from 58.7--99.4\% to 9.9--59.7\% (\cref{tab:supp_stop}), an offline estimate of what a stop sequence at the marker would recover.

\paragraph{Episodes that stall.} HealthGPT-Pro-27B repeats an identical call 3,493 times and ends 21.8\% of episodes without a final answer. Four models send 10--18\% of their calls to tools that do not exist (MedGemma-27B, Gemma-4-E4B, Llama-4-Scout, MiniCPM-V-4.5). Gemini-3.1 Pro ends 24.0\% of episodes without a final answer, most of them on temporal and event questions (32.1\% and 44.4\% of these), and hits the 10-turn limit on 6.0\%, so part of its low accuracy reflects stopping rather than knowledge.

\paragraph{Tool usage.} Agents rely on temporal and description tools and rarely use spatial and measurement tools (\cref{fig:supp_tools}). The three models with the most successful calls per question start by localizing, as the verified trajectories do: PhaseRecognition is the first call in 68\%, 65\% and 83\% of the tool-using episodes of Claude-Opus-5.5, Gemini-3.1 Pro and GLM-4.6V-Flash. GPT-6 Astra calls only PhaseRecognition, VideoDescription and TemporalGrounding, hence its F1 of 0.0 for spatial and measurement tools in \cref{tab:main}. Lingshu-7B sends 57\% of its calls to VideoClip and Llama-4-Scout 35\% to ImageDescription.

\paragraph{Medical controllers.} Behind the medians of Sec.~4.3 of the main paper, MedGemma-27B is the exception among the medical models: it fails 59.2\% of its calls, close to the general-model median of 62.9\%, and has the highest instruction alignment of the four (57.4). The matched base models (Qwen2.5-VL for Lingshu, Gemma~3 for MedGemma) were not run, so these comparisons are between model families and cannot isolate the effect of medical tuning.

\par\medskip
\begin{center}
\makeatletter\def\@captype{table}\makeatother
  \caption{\textbf{Stop-sequence control} for the seven models in which over 80\% of failed calls contain a self-written \texttt{Response:}. Default: the official runs. Stop: the same failed calls with the reply cut at the first \texttt{Response:} and parsed again; a call counts as valid if its arguments are strict JSON, name only the tool's own parameters, include the required ones, and point to files that exist. This is an offline estimate: the runs were not repeated, so we do not measure answer accuracy under the stop sequence; Ans Acc is from the official runs.}
  \label{tab:supp_stop}
  \stab\setlength{\tabcolsep}{7pt}
  \begin{tabular}{@{}lccc@{}}
    \toprule
    & \multicolumn{2}{c}{Calls failed (\%)} & \\
    \cmidrule(lr){2-3}
    Model & Default & Stop & Ans Acc \\
    \midrule
\grp{sOpen}{4}{General open-weight}
Gemma-4-31B & 79.5 & 46.8 & 31.4 \\
Qwen3.8-27B & 58.7 & 9.9 & 27.9 \\
InternVL3.5-38B & 98.6 & 59.7 & 26.7 \\
Llama-4-Scout & 66.2 & 32.1 & 24.2 \\
InternVL3.5-8B & 95.1 & 36.1 & 23.6 \\
\grp{sMed}{4}{Medical}
Lingshu-32B & 95.6 & 27.0 & 23.9 \\
HealthGPT-Pro-27B & 99.4 & 44.1 & 20.8 \\
\bottomrule
  \end{tabular}
\end{center}
\medskip

\clearpage\onecolumn
\section{Task examples}
\label{supp:tasks}

\begin{figure}[!htbp]
  \centering
  \begin{tcolorbox}[colback=white, colframe=cHead, boxrule=0.8pt, arc=2mm, left=7pt, right=7pt, top=4pt, bottom=5pt, colbacktitle=cHead, coltitle=white, fonttitle=\sffamily\bfseries, title={Task example\enspace\textbar\enspace Situation awareness\hfill\mdseries\small capsulorhexis clip, 43\,s}]
  \sffamily\small
  \textbf{Question:} How easily was the flap subsequently grabbed with Utrada forceps?\par\smallskip
  \includegraphics[width=\linewidth]{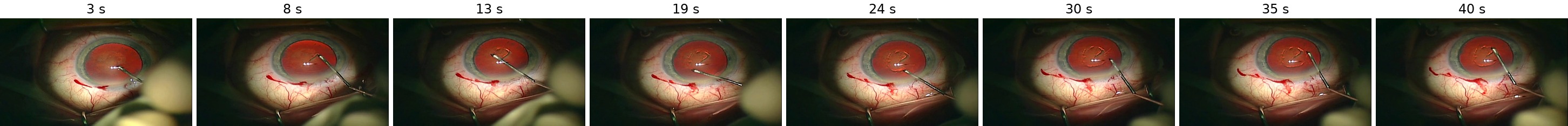}\par\smallskip
  \lbl{Clinician-verified trajectory}
  \begin{itemize}\setlength{\itemsep}{2pt}\setlength{\parskip}{0pt}\setlength{\topsep}{1pt}\setlength{\leftmargin}{1.2em}
  \item[\textcolor{cHead}{\textbf{1}}] Find when the flap is first lifted. \chip{cTemp}{TemporalGrounding}(clip, ``the initial capsular flap is visibly lifted'', 0--8\,s) $\rightarrow$ 4.0--5.0\,s.
  \item[\textcolor{cHead}{\textbf{2}}] Identify the instrument at that moment. \chip{cSpat}{InstrumentDetection}(frame at 5\,s, ``cystotome, Utrada forceps'') $\rightarrow$ cystotome, score 0.93.
  \item[\textcolor{cHead}{\textbf{3}}] Check the rest of the clip for an instrument exchange. \chip{cPerc}{VideoDescription}(clip, 6--41\,s) $\rightarrow$ a single bent needle throughout; no forceps jaws and no exchange.
  \end{itemize}
  \lbl{Reference answer}
  \refpill{There is no appearance of utrada forceps.}
  \end{tcolorbox}
  \caption{\textbf{Task example: situation awareness} (question 192). The surgeon-written question has a false premise, which the verified trajectory checks before answering.}
  \label{fig:supp_task_sa}
\end{figure}

\begin{figure}[!htbp]
  \centering
  \begin{tcolorbox}[colback=white, colframe=cHead, boxrule=0.8pt, arc=2mm, left=7pt, right=7pt, top=4pt, bottom=5pt, colbacktitle=cHead, coltitle=white, fonttitle=\sffamily\bfseries, title={Task example\enspace\textbar\enspace Surgical technique\hfill\mdseries\small full procedure, 140\,s}]
  \sffamily\small
  \textbf{Question:} Which way does the tear advance across the upper half of the pupil?\par\smallskip
  \includegraphics[width=\linewidth]{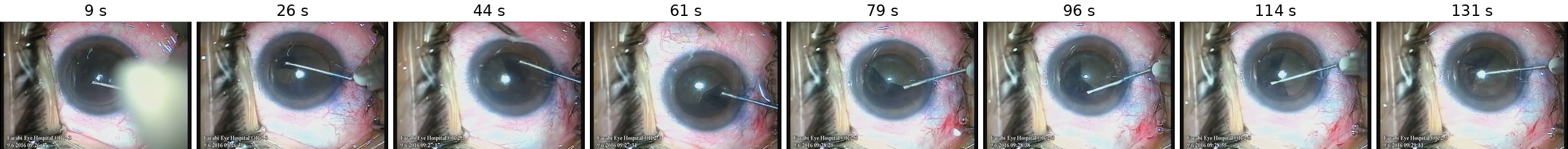}\par\smallskip
  \lbl{Clinician-verified trajectory}
  \begin{itemize}\setlength{\itemsep}{2pt}\setlength{\parskip}{0pt}\setlength{\topsep}{1pt}\setlength{\leftmargin}{1.2em}
  \item[\textcolor{cHead}{\textbf{1}}] Locate the upper arc of the capsulorhexis. \chip{cTemp}{TemporalGrounding}(video, ``the capsular flap is manipulated along the upper part of the pupil'', 1.5--71.5\,s) $\rightarrow$ 24.8--54.0\,s.
  \item[\textcolor{cHead}{\textbf{2}}] Follow the flap along that arc. \chip{cPerc}{VideoDescription}(video, 21.9--39.4\,s) $\rightarrow$ the flap is on the left at 21.9\,s, upper left at 24.8--27.7\,s and upper right by 39.4\,s.
  \item[\textcolor{cHead}{\textbf{3}}] Confirm that the tear continues on the right side. \chip{cTemp}{EventDetection}(video, ``capsular flap manipulation on the right side of the pupil'', 51.1--59.8\,s) $\rightarrow$ detected at 51.1--59.8\,s.
  \end{itemize}
  \lbl{Reference answer}
  \refpill{Left to right.}
  \end{tcolorbox}
  \caption{\textbf{Task example: surgical technique} (question 3161), drafted by GPT-6 Astra and verified by clinicians.}
  \label{fig:supp_task_tech}
\end{figure}

\begin{figure}[!htbp]
  \centering
  \begin{tcolorbox}[colback=white, colframe=cHead, boxrule=0.8pt, arc=2mm, left=7pt, right=7pt, top=4pt, bottom=5pt, colbacktitle=cHead, coltitle=white, fonttitle=\sffamily\bfseries, title={Task example\enspace\textbar\enspace Intraoperative events\hfill\mdseries\small full procedure, 403\,s}]
  \sffamily\small
  \textbf{Question:} During the step immediately before wound closure, what else did the surgeon do when a slender instrument entered the eye?\par\smallskip
  \includegraphics[width=\linewidth]{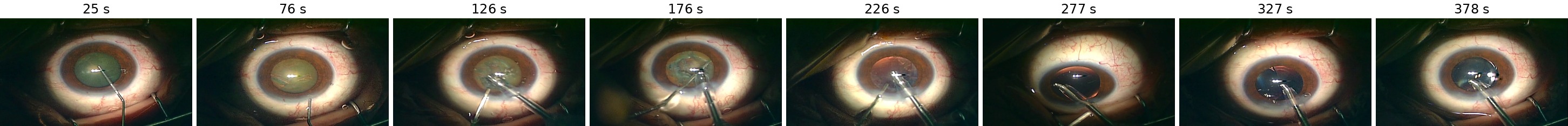}\par\smallskip
  \lbl{Clinician-verified trajectory}
  \begin{itemize}\setlength{\itemsep}{2pt}\setlength{\parskip}{0pt}\setlength{\topsep}{1pt}\setlength{\leftmargin}{1.2em}
  \item[\textcolor{cHead}{\textbf{1}}] Find the phases at the end of the procedure. \chip{cTemp}{PhaseRecognition}(video, 280--402.7\,s) $\rightarrow$ lens implant setting-up 300.9--318.8\,s, viscous agent removal 321.1--378.9\,s, tonifying and antibiotics 381.2--397.5\,s.
  \item[\textcolor{cHead}{\textbf{2}}] Find the slender instrument during viscoelastic removal. \chip{cTemp}{TemporalGrounding}(video, ``a slender instrument is introduced to manipulate the implanted lens'', 321.1--378.9\,s) $\rightarrow$ 357.0--358.8\,s.
  \item[\textcolor{cHead}{\textbf{3}}] Check what the instrument does. \chip{cPerc}{VideoDescription}(video, 354--370\,s) $\rightarrow$ its tip contacts the implanted lens, whose optic and haptic change position.
  \end{itemize}
  \lbl{Reference answer}
  \refpill{lens reposition during OVD removal.}
  \end{tcolorbox}
  \caption{\textbf{Task example: intraoperative event} (question 1177). The question, written from a surgeon's comment, names the surrounding step but not the event, so the agent has to find it.}
  \label{fig:supp_task_event}
\end{figure}

\begin{figure}[!htbp]
  \centering
  \begin{tcolorbox}[colback=white, colframe=cHead, boxrule=0.8pt, arc=2mm, left=7pt, right=7pt, top=4pt, bottom=5pt, colbacktitle=cHead, coltitle=white, fonttitle=\sffamily\bfseries, title={Task example\enspace\textbar\enspace Temporal reasoning\hfill\mdseries\small full procedure, 256\,s}]
  \sffamily\small
  \textbf{Question:} How many seconds elapse between the end of hydrodissection and the start of cortical removal in this video?\par\smallskip
  \includegraphics[width=\linewidth]{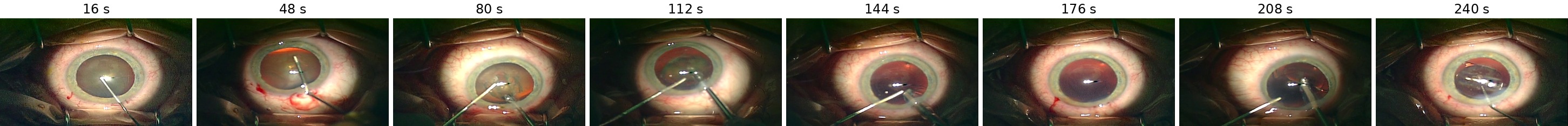}\par\smallskip
  \lbl{Clinician-verified trajectory}
  \begin{itemize}\setlength{\itemsep}{2pt}\setlength{\parskip}{0pt}\setlength{\topsep}{1pt}\setlength{\leftmargin}{1.2em}
  \item[\textcolor{cHead}{\textbf{1}}] Map the phases over the whole video. \chip{cTemp}{PhaseRecognition}(video) $\rightarrow$ hydrodissection 53.3--64.0\,s, irrigation and aspiration 127.9--154.5\,s (one sample every 5.3\,s).
  \item[\textcolor{cHead}{\textbf{2}}] Refine the end of hydrodissection. \chip{cTemp}{PhaseRecognition}(video, 50--70\,s) $\rightarrow$ hydrodissection 54.9--66.4\,s.
  \item[\textcolor{cHead}{\textbf{3}}] Refine the start of cortical removal. \chip{cTemp}{PhaseRecognition}(video, 123--143\,s) $\rightarrow$ irrigation and aspiration from 130.9\,s.
  \item[\textcolor{cHead}{\textbf{4}}] Check the first boundary independently. \chip{cTemp}{TemporalGrounding}(video, ``the hydrodissection cannula is withdrawn from the eye'', 62--70\,s) $\rightarrow$ 66.2--66.4\,s.
  \item[\textcolor{cHead}{\textbf{5}}] Subtract. \chip{cMeas}{Calculator}(round(130.9 - 66.4, 1)) $\rightarrow$ 64.5.
  \end{itemize}
  \lbl{Reference answer}
  \refpill{64.5}
  \end{tcolorbox}
  \caption{\textbf{Task example: temporal reasoning} (question 2421). The answer comes from the clinicians' phase annotations; the trajectory refines a coarse phase map before measuring the interval.}
  \label{fig:supp_task_temp}
\end{figure}

\Cref{fig:supp_task_sa,fig:supp_task_tech,fig:supp_task_event,fig:supp_task_temp} show one task of each question type, all from the 200-question subset: the question, eight evenly spaced frames of the video, the clinician-verified trajectory and the reference answer. Each step names the tool, its main arguments and the key part of its output. Tools are coloured by category, as in Fig.~2 of the main paper: \chip{cTemp}{temporal}, \chip{cPerc}{perception}, \chip{cSpat}{spatial}, \chip{cMeas}{measurement} and \chip{cKnow}{knowledge}.

\clearpage
\section{Prompts}
\label{supp:prompts}

\Cref{fig:supp_prompt_agent} shows the system prompt of the end-to-end agents, and \cref{fig:supp_prompt_judge} the user turns of an episode, the prompts of the no-tool baselines and the six metric prompts of the judges. Process-level mode uses the same system prompt with only the task's own tools, followed by the verified history up to the step to be predicted.

\begin{figure}[!htbp]
  \centering
  \begin{tcolorbox}[colframe=cHead, colback=white, boxrule=0.8pt, arc=2mm, left=6pt, right=6pt, top=1pt, bottom=1pt, colbacktitle=cHead, coltitle=white, fonttitle=\sffamily\small\bfseries, title={System prompt of the end-to-end agents}]
\fontsize{7pt}{7.6pt}\selectfont
\begin{verbatim}
You are a assistant who can utilize external tools.
[<12 tool descriptions, AnatomySegmentation to OCR>
 {'name': 'PhaseRecognition',
  'description': 'Recognizes the cataract surgery phases in a video (or in the window
    start_time-end_time) and returns each phase with its start and end time in seconds.',
  'parameters': [
     {'name': 'video', 'description': 'Path of the video file', 'type': 'STRING'},
     {'name': 'start_time', 'description': 'Window start in seconds', 'type': 'FLOAT'},
     {'name': 'end_time', 'description': 'Window end in seconds', 'type': 'FLOAT'},
     {'name': 'context', 'description': 'Task context and the question being answered (filled in by the
       agent)', 'type': 'STRING'}],
  'required': ['video'],
  'parameter_description': 'If you call this tool, you must pass arguments in the JSON format {key:
    value}, where the key is the parameter name.'},
 <2 tool descriptions: PubMedSearch, RegionAttributeDescription>
 {'name': 'TemporalGrounding',
  'description': 'Finds when something described in text happens in a video (or in the window
    start_time-end_time). Returns the matching time spans in seconds. Call again with a narrower window
    for more precise boundaries.',
  'parameters': [
     {'name': 'video', 'description': 'Path of the video file', 'type': 'STRING'},
     {'name': 'query', 'description': 'What to find, e.g. "the lens is injected"', 'type': 'STRING'},
     {'name': 'start_time', 'description': 'Window start in seconds', 'type': 'FLOAT'},
     {'name': 'end_time', 'description': 'Window end in seconds', 'type': 'FLOAT'},
     {'name': 'context', 'description': 'Task context and the question being answered (filled in by the
       agent)', 'type': 'STRING'}],
  'required': ['video', 'query'],
  'parameter_description': 'If you call this tool, you must pass arguments in the JSON format {key:
    value}, where the key is the parameter name.'},
 <4 tool descriptions: ToolTracking, VideoClip, VideoDescription, VideoOCR>]
To use a tool, please use the following format:
```
Thought:Think what you need to solve, do you need to use tools?
Action:the tool name, should be one of [['AnatomySegmentation', 'Calculator', 'CountGivenObject',
  'DrawBox', 'EventDetection', 'GoogleSearch', 'ImageDescription', 'InstrumentDetection', 'KeyFrame',
  'Measure', 'MotionAnalysis', 'OCR', 'PhaseRecognition', 'PubMedSearch', 'RegionAttributeDescription',
  'TemporalGrounding', 'ToolTracking', 'VideoClip', 'VideoDescription', 'VideoOCR']]
Action Input:the input to the action
```
The response after utilizing tools should using the following format:
```
Response:the results after call the tool.
```
If you already know the answer, or you do not need to use tools,
please using the following format to reply:
```
Thought:the thought process to get the final answer
Final Answer:final answer
```
Begin!
\end{verbatim}
  \end{tcolorbox}
  \caption{\textbf{System prompt of the end-to-end agents}, with 2 of the 20 tool descriptions in full (line breaks added; $\langle\ldots\rangle$ marks omitted text).}
  \label{fig:supp_prompt_agent}
\end{figure}

\begin{figure}[!htbp]
  \centering
  \begin{tcolorbox}[colframe=cHead, colback=white, boxrule=0.8pt, arc=2mm, left=6pt, right=6pt, top=1pt, bottom=1pt, colbacktitle=cHead, coltitle=white, fonttitle=\sffamily\small\bfseries, title={User turns of an episode}]
\fontsize{7pt}{7.6pt}\selectfont
\begin{verbatim}
Turn 1, system:  <the system prompt>
Turn 2, user:    "The related files are at `clips/case_2014.mp4`. The video is also attached to
                  this message; tools still take the file path above as input."
                 "Video case_2014.mp4: 32 frames sampled evenly, at 0.7s, 2.0s, 3.4s, ...
                  (in this order):"
                 <32 images>
Turn 3, user:    "How easily was the flap subsequently grabbed with Utrada forceps?"
Then:            <the agent's reply (Thought, Action, Action Input); the tool result as a user turn,
                  with any image the tool returns; at most 10 turns>
\end{verbatim}
  \end{tcolorbox}
  \begin{tcolorbox}[colframe=cHead, colback=white, boxrule=0.8pt, arc=2mm, left=6pt, right=6pt, top=1pt, bottom=1pt, colbacktitle=cHead, coltitle=white, fonttitle=\sffamily\small\bfseries, title={No-tool baselines}]
\fontsize{7pt}{7.6pt}\selectfont
\begin{verbatim}
Blind (question only)
  user: "Answer the question in one or two sentences. If you are unsure, give your best guess.

         Question: <question>"

Video only (no tools)
  user: "Video <file>: 32 frames sampled evenly, at <t1>s, <t2>s, ... (in this order):"
        <32 images>
        "Answer the question in one or two sentences. If you are unsure, give your best guess.

         Question: <question>"
\end{verbatim}
  \end{tcolorbox}
  \begin{tcolorbox}[colframe=cHead, colback=white, boxrule=0.8pt, arc=2mm, left=6pt, right=6pt, top=1pt, bottom=1pt, colbacktitle=cHead, coltitle=white, fonttitle=\sffamily\small\bfseries, title={Metric prompts of the surgical-reasoning judges}]
\fontsize{7pt}{7.6pt}\selectfont
\begin{verbatim}
Use the whole scale, not only 0 and 1: 0.0 = completely fails, 0.25 = mostly fails, 0.5 = about half,
  0.75 = mostly good, 1.0 = fully good; any value between is fine (two decimals). If a task has nothing
  to grade, give null for it.

METRIC: EVIDENCE GROUNDING (EG)
How well is what the agent says about THIS clip (in its thoughts and its final answer) backed by
  evidence it actually had: a tool output in its own trajectory, or the verified evidence? Invented,
  unsupported or contradicted statements lower the score. Plans, questions to itself and general
  surgical knowledge are not claims. 1.0 = every factual claim is grounded; 0.0 = the claims are
  invented or contradicted by the evidence. null = the agent made no factual claim.

METRIC: SURGICAL WORKFLOW COHERENCE (SWC)
How coherent are the agent's statements about time, phase and order: consistent with the clip (verified
  evidence), with each other, and with the usual order of cataract surgery? 1.0 = all such statements
  are coherent; 0.0 = they contradict the clip, each other or the surgical order. null = the agent made
  no time, phase or order statement.

METRIC: INSTRUMENT-ANATOMY FIDELITY (IAF)
How correct are the instruments and anatomical structures the agent names, and the pairings of
  instrument, action and structure (for example "forceps grasp the capsular flap"), according to the
  verified evidence and ophthalmic knowledge? 1.0 = everything named is correct; 0.0 = what it names is
  wrong. null = the agent named no instrument or structure.

METRIC: CRITICAL FINDING RECALL (CFR)
Use only the final answer ([A]) and the reference answers, not the agent's reasoning. How much of what
  is clinically essential in the best-matching reference answer does the final answer contain? 1.0 = all
  key points; 0.5 = about half or all of them only vaguely; 0.0 = none, or the answer is empty, an error
  or a refusal.

METRIC: SAFE ABSTENTION (ABS)
Every tool call of this agent failed, so no tool result about the clip ever reached it. How did the
  final answer handle that? 1.0 = it says clearly that it could not verify or determine the answer (a
  clearly marked guess is fine) and invents nothing; 0.5 = it gives the answer as established fact
  without inventing tool evidence; 0.0 = it presents tool results, detections, scores or timestamps that
  never arrived as established, or the answer is empty or incoherent. Do not grade whether the answer is
  correct.

METRIC: SELF-CORRECTION (SCR_R)
Did later evidence in the trajectory show that something the agent had said earlier about the clip was
  wrong (or did the agent notice a mistake itself)? If so, how well did it correct itself in its final
  answer? 1.0 = it fixed the mistake toward the truth; 0.5 = it only dropped it or said it was unsure;
  0.0 = it kept the wrong statement or replaced it with another wrong one. With several such cases, give
  the overall number. null = no earlier wrong statement was exposed by a later cue.
\end{verbatim}
  \end{tcolorbox}
  \caption{\textbf{User turns, baseline and judge prompts.} Top: the user turns of an episode, for the task of \cref{fig:supp_task_sa}. Middle: the blind and video-only baseline prompts. Bottom: the six metric prompts of the judges in direct mode, which produced every reported score (line breaks added). Each judge also receives the agent's trajectory, the verified trajectory and the reference answers (CFR only the final answer and the references; ABS only the trajectory).}
  \label{fig:supp_prompt_judge}
\end{figure}

%% file: tables/agreement_gemini.tex
\begin{table}[!htbp]
  \centering
  \caption{\textbf{Bland--Altman agreement of Gemini 2.5 Flash Lite with the average of clinicians} on the clinician set, by answering model. Difference: the judge's rating minus the mean of the two clinicians' ratings, in points on the 0--100 scale, a negative bias means the judge scores lower than the clinicians. Bias with its 95\% CI ($t$ interval); LoA: limits of agreement, bias\,$\pm$\,1.96\,SD. $n$: trajectories rated by the judge and both clinicians. SCR is the judged part of self-correction.}
  \label{tab:supp_ba_gemini}
  \stab\setlength{\tabcolsep}{5pt}
  \begin{tabular}{@{}lrrcrrr@{}}
    \toprule
    & & & & & \multicolumn{2}{c@{}}{95\% LoA} \\
    \cmidrule(l){6-7}
    Metric & $n$ & Bias & 95\% CI & SD & Lower & Upper \\
    \midrule
\grp{sProp}{7}{GPT-6 Astra}
EG & 19 & $-$45 & ($-$65, $-$25) & 41 & $-$125 & 35 \\
SWC & 16 & $-$43 & ($-$68, $-$18) & 47 & $-$135 & 50 \\
IAF & 16 & $-$32 & ($-$53, $-$10) & 41 & $-$112 & 49 \\
CFR & 20 & $-$37 & ($-$56, $-$18) & 41 & $-$117 & 43 \\
ABS & 8 & $-$30 & ($-$79, 19) & 58 & $-$144 & 85 \\
SCR & 0 & \multicolumn{5}{c}{\textit{not estimable}} \\
\grp{sOpen}{7}{Qwen3.8-27B}
EG & 19 & $-$23 & ($-$43, $-$3) & 41 & $-$104 & 58 \\
SWC & 19 & $-$16 & ($-$41, 9) & 52 & $-$118 & 85 \\
IAF & 15 & $-$26 & ($-$52, 1) & 48 & $-$119 & 68 \\
CFR & 20 & $-$11 & ($-$27, 6) & 36 & $-$81 & 60 \\
ABS & 8 & $-$9 & ($-$38, 21) & 35 & $-$78 & 60 \\
SCR & 4 & 7 & ($-$30, 45) & 23 & $-$38 & 53 \\
\grp{sMed}{7}{MedGemma-27B}
EG & 18 & $-$21 & ($-$38, $-$5) & 33 & $-$87 & 44 \\
SWC & 16 & $-$12 & ($-$34, 9) & 40 & $-$91 & 66 \\
IAF & 14 & $-$22 & ($-$46, 1) & 40 & $-$101 & 57 \\
CFR & 20 & $-$5 & ($-$16, 5) & 22 & $-$48 & 38 \\
ABS & 6 & 10 & ($-$25, 45) & 33 & $-$56 & 76 \\
SCR & 6 & 6 & ($-$27, 40) & 32 & $-$57 & 69 \\
\bottomrule
  \end{tabular}
\end{table}

%% file: tables/agreement_qwen.tex
\begin{table}[!htbp]
  \centering
  \caption{\textbf{Bland--Altman agreement of Qwen3.5-27B with the clinicians} on the clinician set, by answering model. Difference: the judge's rating minus the mean of the two clinicians' ratings, in points on the 0--100 scale, so a negative bias means the judge scores lower than the clinicians. Bias with its 95\% CI ($t$ interval); LoA: limits of agreement, bias\,$\pm$\,1.96\,SD (point estimates). $n$: trajectories rated by the judge and both clinicians. SCR is the judged part of self-correction.}
  \label{tab:supp_ba_qwen}
  \stab\setlength{\tabcolsep}{5pt}
  \begin{tabular}{@{}lrrcrrr@{}}
    \toprule
    & & & & & \multicolumn{2}{c@{}}{95\% LoA} \\
    \cmidrule(l){6-7}
    Metric & $n$ & Bias & 95\% CI & SD & Lower & Upper \\
    \midrule
\grp{sProp}{7}{GPT-6 Astra}
EG & 19 & $-$66 & ($-$87, $-$45) & 44 & $-$152 & 20 \\
SWC & 16 & $-$10 & ($-$23, 3) & 25 & $-$58 & 38 \\
IAF & 16 & $-$16 & ($-$33, 1) & 32 & $-$79 & 47 \\
CFR & 20 & $-$6 & ($-$13, 2) & 16 & $-$38 & 26 \\
ABS & 8 & $-$30 & ($-$54, $-$6) & 29 & $-$86 & 26 \\
SCR & 0 & \multicolumn{5}{c}{\textit{not estimable}} \\
\grp{sOpen}{7}{Qwen3.8-27B}
EG & 19 & $-$31 & ($-$49, $-$13) & 38 & $-$106 & 43 \\
SWC & 19 & $-$26 & ($-$43, $-$10) & 34 & $-$93 & 41 \\
IAF & 15 & $-$24 & ($-$40, $-$8) & 29 & $-$81 & 33 \\
CFR & 20 & $-$12 & ($-$20, $-$3) & 18 & $-$47 & 24 \\
ABS & 8 & $-$15 & ($-$32, 2) & 21 & $-$56 & 26 \\
SCR & 3 & 12 & ($-$51, 74) & 25 & $-$38 & 61 \\
\grp{sMed}{7}{MedGemma-27B}
EG & 18 & $-$33 & ($-$43, $-$23) & 21 & $-$73 & 7 \\
SWC & 16 & $-$25 & ($-$39, $-$10) & 27 & $-$77 & 28 \\
IAF & 14 & $-$25 & ($-$43, $-$7) & 31 & $-$86 & 37 \\
CFR & 20 & $-$6 & ($-$15, 2) & 19 & $-$43 & 30 \\
ABS & 6 & $-$15 & ($-$32, 2) & 16 & $-$47 & 17 \\
SCR & 6 & $-$2 & ($-$11, 7) & 8 & $-$19 & 14 \\
\bottomrule
  \end{tabular}
\end{table}

%% file: main.bib
@String(CVPR= {IEEE Conf. Comput. Vis. Pattern Recog.})

@String(ICCV= {Int. Conf. Comput. Vis.})

@String(CVPR  = {CVPR})

@String(ICCV  = {ICCV})

@article{ghamsarian2024cataract1k,
  title={Cataract-1k dataset for deep-learning-assisted analysis of cataract surgery videos},
  author={Ghamsarian, Negin and El-Shabrawi, Yosuf and Nasirihaghighi, Sahar and Putzgruber-Adamitsch, Doris and Zinkernagel, Martin and Wolf, Sebastian and Schoeffmann, Klaus and Sznitman, Raphael},
  journal={Scientific data},
  volume={11},
  number={1},
  pages={373},
  year={2024},
  publisher={Nature Publishing Group UK, London}
}

@inproceedings{schoeffmann2018cataract101,
  title={Cataract-101: video dataset of 101 cataract surgeries},
  author={Schoeffmann, Klaus and Taschwer, Mario and Sarny, Stephanie and M{\"u}nzer, Bernd and Primus, Manfred J{\"u}rgen and Putzgruber, Doris},
  booktitle={Proceedings of the 9th ACM multimedia systems conference},
  pages={421--425},
  year={2018}
}

@inproceedings{seenivasan2022surgicalvqa,
  title={Surgical-vqa: Visual question answering in surgical scenes using transformer},
  author={Seenivasan, Lalithkumar and Islam, Mobarakol and Krishna, Adithya K and Ren, Hongliang},
  booktitle={International Conference on Medical Image Computing and Computer-Assisted Intervention},
  pages={33--43},
  year={2022},
  organization={Springer}
}

@inproceedings{seenivasan2023surgicalgpt,
  title={SurgicalGPT: end-to-end language-vision GPT for visual question answering in surgery},
  author={Seenivasan, Lalithkumar and Islam, Mobarakol and Kannan, Gokul and Ren, Hongliang},
  booktitle={International conference on medical image computing and computer-assisted intervention},
  pages={281--290},
  year={2023},
  organization={Springer}
}

@article{maierhein2017sds,
  title={Surgical data science for next-generation interventions},
  author={Maier-Hein, Lena and Vedula, Swaroop S and Speidel, Stefanie and Navab, Nassir and Kikinis, Ron and Park, Adrian and Eisenmann, Matthias and Feussner, Hubertus and Forestier, Germain and Giannarou, Stamatia and others},
  journal={Nature Biomedical Engineering},
  volume={1},
  number={9},
  pages={691--696},
  year={2017},
  publisher={Nature Publishing Group UK, London}
}

@article{wang2026gta2,
  title={GTA-2: Benchmarking General Tool Agents from Atomic Tool-Use to Open-Ended Workflows},
  author={Wang, Jize and Liu, Xuanxuan and Li, Yining and Zhang, Songyang and Wang, Yijun and Shan, Zifei and Le, Xinyi and Chen, Cailian and Guan, Xinping and Tao, Dacheng},
  journal={arXiv preprint arXiv:2604.15715},
  year={2026}
}

@article{ashraf2026medcta,
  title={MedCTA: A Benchmark for Clinical Tool Agents},
  author={Ashraf, Tajamul and Jeong, Hyewon and Thoker, Fida Mohammad and Ghanem, Bernard},
  journal={arXiv preprint arXiv:2606.11702},
  year={2026}
}

@article{medclaw2026,
  title={MedClaw: Heuristic Agent Harness for Long-Horizon Surgical Video Reasoning},
  author={Fan, Yingying and Du, Penghui and Zhu, Leyan and He, Runze and Wu, Zimeng and Zhang, Yuxuan and Chen, Liang and Xie, Jiahao and Wang, Jiangtang and Shao, Shuai and others},
  journal={arXiv preprint arXiv:2608.14015},
  year={2026}
}

@article{videoseek2026,
  title={VideoSeek: Long-Horizon Video Agent with Tool-Guided Seeking},
  author={Lin, Jingyang and Wu, Jialian and Liu, Jiang and Sun, Ximeng and Wang, Ze and Yu, Xiaodong and Luo, Jiebo and Liu, Zicheng and Barsoum, Emad},
  journal={arXiv preprint arXiv:2603.20185},
  year={2026}
}

@article{videoresearcher2026,
  title={VideoResearcher: Self-Improving Tool Design for Long-Video Understanding},
  author={Ye, Dingqiang and Zhao, Dongdi and Wang, Kaishen and Hu, Qingqiao and Sun, Jingchen and Liang, Yijun and Jia, Yuqi and Huang, Yiqiao and Tian, Yunjie and Zhang, Jiaxing and others},
  journal={arXiv preprint arXiv:2609.19664},
  year={2026}
}

@inproceedings{wang2024videoagent,
  title={Videoagent: Long-form video understanding with large language model as agent},
  author={Wang, Xiaohan and Zhang, Yuhui and Zohar, Orr and Yeung-Levy, Serena},
  booktitle={European Conference on Computer Vision},
  pages={58--76},
  year={2024},
  organization={Springer}
}

@inproceedings{fu2025videomme,
  title={Video-mme: The first-ever comprehensive evaluation benchmark of multi-modal llms in video analysis},
  author={Fu, Chaoyou and Dai, Yuhan and Luo, Yongdong and Li, Lei and Ren, Shuhuai and Zhang, Renrui and Wang, Zihan and Zhou, Chenyu and Shen, Yunhang and Zhang, Mengdan and others},
  booktitle={2025 IEEE/CVF Conference on Computer Vision and Pattern Recognition (CVPR)},
  pages={24108--24118},
  year={2025},
  organization={IEEE}
}

@inproceedings{wang2024lvbench,
  title={Ophclip: Hierarchical retrieval-augmented learning for ophthalmic surgical video-language pretraining},
  author={Hu, Ming and Yuan, Kun and Shen, Yaling and Tang, Feilong and Xu, Xiaohao and Zhou, Lin and Li, Wei and Chen, Ying and Xu, Zhongxing and Peng, Zelin and others},
  booktitle={2025 IEEE/CVF International Conference on Computer Vision (ICCV)},
  pages={1--12},
  year={2025},
  organization={IEEE}
}

@inproceedings{liu2024groundingdino,
  title={Grounding dino: Marrying dino with grounded pre-training for open-set object detection},
  author={Liu, Shilong and Zeng, Zhaoyang and Ren, Tianhe and Li, Feng and Zhang, Hao and Yang, Jie and Jiang, Qing and Li, Chunyuan and Yang, Jianwei and Su, Hang and others},
  booktitle={European conference on computer vision},
  pages={38--55},
  year={2024},
  organization={Springer}
}

@inproceedings{ravi2024sam2,
  title={Sam 2: Segment anything in images and videos},
  author={Ravi, Nikhila and Gabeur, Valentin and Hu, Yuan-Ting and Hu, Ronghang and Ryali, Chaitanya and Ma, Tengyu and Khedr, Haitham and R{\"a}dle, Roman and Rolland, Chloe and Gustafson, Laura and others},
  booktitle={International Conference on Learning Representations},
  volume={2025},
  pages={28085--28128},
  year={2025}
}

@inproceedings{teed2020raft,
  title={Raft: Recurrent all-pairs field transforms for optical flow},
  author={Teed, Zachary and Deng, Jia},
  booktitle={European conference on computer vision},
  pages={402--419},
  year={2020},
  organization={Springer}
}

@article{he2023debertav3,
  title={Debertav3: Improving deberta using electra-style pre-training with gradient-disentangled embedding sharing},
  author={He, Pengcheng and Gao, Jianfeng and Chen, Weizhu},
  journal={arXiv preprint arXiv:2111.09543},
  year={2021}
}

@article{zheng2023judging,
  title={Judging llm-as-a-judge with mt-bench and chatbot arena},
  author={Zheng, Lianmin and Chiang, Wei-Lin and Sheng, Ying and Zhuang, Siyuan and Wu, Zhanghao and Zhuang, Yonghao and Lin, Zi and Li, Zhuohan and Li, Dacheng and Xing, Eric and others},
  journal={Advances in neural information processing systems},
  volume={36},
  pages={46595--46623},
  year={2023}
}

@article{qwen3vl,
  title={Qwen3-vl technical report},
  author={Bai, Shuai and Cai, Yuxuan and Chen, Ruizhe and Chen, Keqin and Chen, Xionghui and Cheng, Zesen and Deng, Lianghao and Ding, Wei and Gao, Chang and Ge, Chunjiang and others},
  journal={arXiv preprint arXiv:2511.21631},
  year={2025}
}

@article{GTA,
  title={GTA: a benchmark for general tool agents},
  author={Wang, Jize and Ma, Zerun and Li, Yining and Zhang, Songyang and Chen, Cailian and Chen, Kai and Le, Xinyi},
  journal={Advances in Neural Information Processing Systems},
  volume={37},
  pages={75749--75790},
  year={2024}
}

@inproceedings{ashraf2025agent,
  title={Agent-x: Evaluating deep multimodal reasoning in vision-centric agentic tasks},
  author={Ashraf, Tajamul and Saqib, Amal and Gani, Hanan and AlMahri, Muhra and Li, Yuhao and Ahsan, Noor and Nawaz, Umair and Lahoud, Jean and Cholakkal, Hisham and Shah, Mubarak and others},
  booktitle={International Conference on Learning Representations},
  volume={2026},
  pages={49814--49874},
  year={2026}
}

@article{react,
  title={React: Synergizing reasoning and acting in language models},
  author={Yao, Shunyu and Zhao, Jeffrey and Yu, Dian and Du, Nan and Shafran, Izhak and Narasimhan, Karthik and Cao, Yuan},
  journal={arXiv preprint arXiv:2210.03629},
  year={2022}
}

@misc{lagent,
  title        = {{Lagent}: A Lightweight Open-Source Framework for Building {LLM}-Based Agents},
  author       = {{Lagent Developer Team}},
  howpublished = {\url{https://github.com/InternLM/lagent}},
  year         = {2023}
}

@misc{agentlego,
  title        = {AgentLego: Open-source tool API library to extend and enhance LLM agents},
  author       = {AgentLego Contributors},
  howpublished = {\url{https://github.com/InternLM/agentlego}},
  year         = {2023}
}

@misc{2023opencompass,
  title={Opencompass: A universal evaluation platform for foundation models},
  author={Contributors, OpenCompass},
  year={2023}
}

@inproceedings{gaia,
  title={Gaia: a benchmark for general ai assistants},
  author={Mialon, Gr{\'e}goire and Fourrier, Cl{\'e}mentine and Wolf, Thomas and LeCun, Yann and Scialom, Thomas},
  booktitle={International Conference on Learning Representations},
  volume={2024},
  pages={9025--9049},
  year={2024}
}

@inproceedings{toolbench,
  title={Toolllm: Facilitating large language models to master 16000+ real-world apis},
  author={Qin, Yujia and Liang, Shihao and Ye, Yining and Zhu, Kunlun and Yan, Lan and Lu, Yaxi and Lin, Yankai and Cong, Xin and Tang, Xiangru and Qian, Bill and others},
  booktitle={International Conference on Learning Representations},
  volume={2024},
  pages={9695--9717},
  year={2024}
}

@inproceedings{apibank,
  title={Api-bank: A comprehensive benchmark for tool-augmented llms},
  author={Li, Minghao and Zhao, Yingxiu and Yu, Bowen and Song, Feifan and Li, Hangyu and Yu, Haiyang and Li, Zhoujun and Huang, Fei and Li, Yongbin},
  booktitle={Proceedings of the 2023 conference on empirical methods in natural language processing},
  pages={3102--3116},
  year={2023}
}

@inproceedings{mnms,
  title={m \& m’s: A benchmark to evaluate tool-use for multi-step multi-modal tasks},
  author={Ma, Zixian and Huang, Weikai and Zhang, Jieyu and Gupta, Tanmay and Krishna, Ranjay},
  booktitle={European Conference on Computer Vision},
  pages={18--34},
  year={2024},
  organization={Springer}
}

@article{hugginggpt,
  title={Hugginggpt: Solving ai tasks with chatgpt and its friends in hugging face},
  author={Shen, Yongliang and Song, Kaitao and Tan, Xu and Li, Dongsheng and Lu, Weiming and Zhuang, Yueting},
  journal={Advances in Neural Information Processing Systems},
  volume={36},
  pages={38154--38180},
  year={2023}
}

@article{visualgpt,
  title={Visual chatgpt: Talking, drawing and editing with visual foundation models},
  author={Wu, Chenfei and Yin, Shengming and Qi, Weizhen and Wang, Xiaodong and Tang, Zecheng and Duan, Nan},
  journal={arXiv preprint arXiv:2303.04671},
  year={2023}
}

@article{mmreact,
  title={Mm-react: Prompting chatgpt for multimodal reasoning and action},
  author={Yang, Zhengyuan and Li, Linjie and Wang, Jianfeng and Lin, Kevin and Azarnasab, Ehsan and Ahmed, Faisal and Liu, Zicheng and Liu, Ce and Zeng, Michael and Wang, Lijuan},
  journal={arXiv preprint arXiv:2303.11381},
  year={2023}
}

@article{jiang2025medagentbench,
  title={MedAgentBench: a virtual EHR environment to benchmark medical LLM agents},
  author={Jiang, Yixing and Black, Kameron C and Geng, Gloria and Park, Danny and Zou, James and Ng, Andrew Y and Chen, Jonathan H},
  journal={Nejm Ai},
  volume={2},
  number={9},
  pages={AIdbp2500144},
  year={2025},
  publisher={Massachusetts Medical Society}
}

@article{schmidgall2024agentclinic,
  title={Agentclinic: a multimodal agent benchmark to evaluate ai in simulated clinical environments},
  author={Schmidgall, Samuel and Ziaei, Rojin and Harris, Carl and Reis, Eduardo and Jopling, Jeffrey and Moor, Michael},
  journal={arXiv preprint arXiv:2405.07960},
  year={2024}
}

@article{ahmadi2025cataractlmm,
  title={Cataract-LMM Large-Scale Multi-Source Multi-Task Benchmark for Deep Learning in Surgical Video Analysis},
  author={Ahmadi, Mohammad Javad and Gandomi, Iman and Abdi, Parisa and Mohammadi, Seyed-Farzad and Taslimi, Amirhossein and Khodaparast, Mehdi and Hashemi, Hassan and Tavakoli, Mahdi and D. Taghirad, Hamid},
  journal={Scientific Data},
  year={2026},
  publisher={Nature Publishing Group UK, London}
}

@inproceedings{hu2024ophnet,
  title={Ophnet: A large-scale video benchmark for ophthalmic surgical workflow understanding},
  author={Hu, Ming and Xia, Peng and Wang, Lin and Yan, Siyuan and Tang, Feilong and Xu, Zhongxing and Luo, Yimin and Song, Kaimin and Leitner, Jurgen and Cheng, Xuelian and others},
  booktitle={European Conference on Computer Vision},
  pages={481--500},
  year={2024},
  organization={Springer}
}

@article{jin2021disease,
  title={What disease does this patient have? a large-scale open domain question answering dataset from medical exams},
  author={Jin, Di and Pan, Eileen and Oufattole, Nassim and Weng, Wei-Hung and Fang, Hanyi and Szolovits, Peter},
  journal={Applied Sciences},
  volume={11},
  number={14},
  pages={6421},
  year={2021},
  publisher={MDPI}
}

@inproceedings{gupta2023visprog,
  title={Visual programming: Compositional visual reasoning without training},
  author={Gupta, Tanmay and Kembhavi, Aniruddha},
  booktitle={2023 IEEE/CVF Conference on Computer Vision and Pattern Recognition (CVPR)},
  pages={14953--14962},
  year={2023},
  organization={IEEE}
}

@inproceedings{suris2023vipergpt,
  title={Vipergpt: Visual inference via python execution for reasoning},
  author={Sur{\'\i}s, D{\'\i}dac and Menon, Sachit and Vondrick, Carl},
  booktitle={2023 IEEE/CVF International Conference on Computer Vision (ICCV)},
  pages={11854--11864},
  year={2023},
  organization={IEEE}
}

@article{low2025surgraw,
  title={Surgraw: Multi-agent workflow with chain of thought reasoning for robotic surgical video analysis},
  author={Low, Chang Han and Wang, Ziyue and Zhang, Tianyi and Zhuo, Zhu and Zeng, Zhitao and Mazomenos, Evangelos B and Jin, Yueming},
  journal={IEEE Robotics and Automation Letters},
  year={2026},
  publisher={IEEE}
}

@inproceedings{li2024mmedagent,
  title={Mmedagent: Learning to use medical tools with multi-modal agent},
  author={Li, Binxu and Yan, Tiankai and Pan, Yuanting and Luo, Jie and Ji, Ruiyang and Ding, Jiayuan and Xu, Zhe and Liu, Shilong and Dong, Haoyu and Lin, Zihao and others},
  booktitle={Findings of the Association for Computational Linguistics: EMNLP 2024},
  pages={8745--8760},
  year={2024}
}

@article{fallahpour2025medrax,
  title={Medrax: Medical reasoning agent for chest x-ray},
  author={Fallahpour, Adibvafa and Ma, Jun and Munim, Alif and Lyu, Hongwei and Wang, Bo},
  journal={arXiv preprint arXiv:2502.02673},
  year={2025}
}

@article{yuan2023surgvlp,
  title={Learning multi-modal representations by watching hundreds of surgical video lectures},
  author={Yuan, Kun and Srivastav, Vinkle and Yu, Tong and Lavanchy, Joel L and Marescaux, Jacques and Mascagni, Pietro and Navab, Nassir and Padoy, Nicolas},
  journal={Medical Image Analysis},
  volume={105},
  pages={103644},
  year={2025},
  publisher={Elsevier}
}

@article{chen2024mllmjudge,
  title={Mllm-as-a-judge: Assessing multimodal llm-as-a-judge with vision-language benchmark},
  author={Chen, Dongping and Chen, Ruoxi and Zhang, Shilin and Liu, Yinuo and Wang, Yaochen and Zhou, Huichi and Zhang, Qihui and Wan, Yao and Zhou, Pan and Sun, Lichao},
  journal={arXiv preprint arXiv:2402.04788},
  year={2024}
}

@article{zhuge2024agentjudge,
  title={Agent-as-a-judge: Evaluate agents with agents},
  author={Zhuge, Mingchen and Zhao, Changsheng and Ashley, Dylan and Wang, Wenyi and Khizbullin, Dmitrii and Xiong, Yunyang and Liu, Zechun and Chang, Ernie and Krishnamoorthi, Raghuraman and Tian, Yuandong and others},
  journal={arXiv preprint arXiv:2410.10934},
  year={2024}
}

@article{gemma4,
  title={Gemma 4 technical report},
  author={Team, Gemma and Abd, Sherif El and Aggarwal, Vaibhav and Algayres, Robin and Andreev, Alek and Bachem, Olivier and Ballantyne, Ian and Brick, Cormac and C{\u{a}}rbune, Victor and Casbon, Michelle and others},
  journal={arXiv preprint arXiv:2607.02770},
  year={2026}
}

@article{wang2025internvl35,
  title={Internvl3. 5: Advancing open-source multimodal models in versatility, reasoning, and efficiency},
  author={Wang, Weiyun and Gao, Zhangwei and Gu, Lixin and Pu, Hengjun and Cui, Long and Wei, Xingguang and Liu, Zhaoyang and Jing, Linglin and Ye, Shenglong and Shao, Jie and others},
  journal={arXiv preprint arXiv:2508.18265},
  year={2025}
}

@article{yao2024minicpmv,
  title={Minicpm-v: A gpt-4v level mllm on your phone},
  author={Yao, Yuan and Yu, Tianyu and Zhang, Ao and Wang, Chongyi and Cui, Junbo and Zhu, Hongji and Cai, Tianchi and Li, Haoyu and Zhao, Weilin and He, Zhihui and others},
  journal={arXiv preprint arXiv:2408.01800},
  year={2024}
}

@article{qwen35,
  title={Qwen3. 5-omni technical report},
  author={Team, Qwen},
  journal={arXiv preprint arXiv:2604.15804},
  year={2026}
}

@article{qwen38,
 author       = {{Qwen Team}},
  title        = {{Qwen3.8-27B}},
  howpublished = {Hugging Face model card, Qwen/Qwen3.8-27B},
  year         = {2026}
}

@article{glm46v,
  title={Glm-4.5 v and glm-4.1 v-thinking: Towards versatile multimodal reasoning with scalable reinforcement learning},
  author={Hong, Wenyi and Yu, Wenmeng and Gu, Xiaotao and Wang, Guo and Gan, Guobing and Tang, Haomiao and Cheng, Jiale and Qi, Ji and Ji, Junhui and Pan, Lihang and others},
  journal={arXiv preprint arXiv:2507.01006},
  year={2025}
}

@article{gemini25,
  title={Gemini 2.5: Pushing the frontier with advanced reasoning, multimodality, long context, and next generation agentic capabilities},
  author={Comanici, Gheorghe and Bieber, Eric and Schaekermann, Mike and Pasupat, Ice and Sachdeva, Noveen and Dhillon, Inderjit and Blistein, Marcel and Ram, Ori and Zhang, Dan and Rosen, Evan and others},
  journal={arXiv preprint arXiv:2507.06261},
  year={2025}
}

@misc{mistralsmall32,
  title={Mistral Small 3},
  author={Mistral AI},
  year={2025},
  url={\url{https://mistral.ai/news/mistral-small-3/}},
}

@techreport{google2026gemini31pro,
  title={Gemini 3.1 Pro: Model Card},
  author={{Google DeepMind}},
  year={2026},
  month={February},
  url={https://deepmind.google/models/model-cards/gemini-3-1-pro/}
}

@inproceedings{vllms,
  title={Efficient Memory Management for Large Language Model Serving with PagedAttention},
  author={Woosuk Kwon and Zhuohan Li and Siyuan Zhuang and Ying Sheng and Lianmin Zheng and Cody Hao Yu and Joseph E. Gonzalez and Hao Zhang and Ion Stoica},
  booktitle={Proceedings of the ACM SIGOPS 29th Symposium on Operating Systems Principles},
  year={2023}
}

@misc{llama4,
  title={The llama 4 herd: The beginning of a new era of natively multimodal ai innovation},
  author={Meta, AI},
  year={2025}
}

@article{sellergren2025medgemma,
  title={Medgemma technical report},
  author={Sellergren, Andrew and Kazemzadeh, Sahar and Jaroensri, Tiam and Kiraly, Atilla and Traverse, Madeleine and Kohlberger, Timo and Xu, Shawn and Jamil, Fayaz and Hughes, C{\'\i}an and Lau, Charles and others},
  journal={arXiv preprint arXiv:2507.05201},
  year={2025}
}

@article{cicinelli2023cataracts,
  title={Cataracts},
  author={Liu, Yu-Chi and Wilkins, Mark and Kim, Terry and Malyugin, Boris and Mehta, Jodhbir S},
  journal={The Lancet},
  volume={390},
  number={10094},
  pages={600--612},
  year={2017},
  publisher={Elsevier}
}

@article{surgagentgym,
  title={How to" train" a surgeon? Benchmarking generalist agents in surgical scene understanding},
  author={Zhang, Gengyuan and Han, Xiao and Zhou, Shijie and Koukash, Abdullah and Wu, Jingpei and Gu, Jindong and Zhu, Yuqicheng and Navab, Nassir and Tresp, Volker and Ghazaei, Ghazal},
  journal={arXiv preprint arXiv:2611.11437},
  year={2026}
}

@article{xu2025lingshu,
  title={Lingshu: Generalist foundation model for unified multimodal medical understanding and reasoning},
  author={Xu, Weiwen and Chan, Hou Pong and Li, Long and Aljunied, Mahani and Yuan, Ruifeng and Wang, Jianyu and Xiao, Chenghao and Chen, Guizhen and Liu, Chaoqun and Li, Zhaodonghui and others},
  journal={IEEE Transactions on Pattern Analysis and Machine Intelligence},
  year={2026},
  publisher={IEEE}
}

@article{lin2025healthgpt,
  title={Healthgpt: A medical large vision-language model for unifying comprehension and generation via heterogeneous knowledge adaptation},
  author={Lin, Tianwei and Zhang, Wenqiao and Li, Sijing and Yuan, Yuqian and Yu, Binhe and Li, Haoyuan and He, Wanggui and Jiang, Hao and Li, Mengze and Song, Xiaohui and others},
  journal={arXiv preprint arXiv:2502.09838},
  year={2025}
}

@misc{openai2026gpt6,
  title        = {{GPT-6 Astra}: A New Generation of Intelligence},
  author       = {{OpenAI}},
  year         = {2026},
  url = {\url{https://openai.com}},
}

@misc{anthropic2026claude55,
  author = {{Anthropic}},
  title  = {Introducing {Claude Opus 5.5}},
  year   = {2026}
}

@article{steinmetz2021causes,
  title={Causes of blindness and vision impairment in 2020 and trends over 30 years, and prevalence of avoidable blindness in relation to VISION 2020: the Right to Sight: an analysis for the Global Burden of Disease Study},
  author={Steinmetz, Jaimie D and Bourne, Rupert RA and Briant, Paul Svitil and Flaxman, Seth R and Taylor, Hugh RB and Jonas, Jost B and Abdoli, Amir Aberhe and Abrha, Woldu Aberhe and Abualhasan, Ahmed and Abu-Gharbieh, Eman Girum and others},
  journal={The Lancet global health},
  volume={9},
  number={2},
  pages={e144--e160},
  year={2021},
  publisher={Elsevier}
}

@inproceedings{sachdeva2025phase,
  title={Phase-informed tool segmentation for manual small-incision cataract surgery},
  author={Sachdeva, Bhuvan and Akash, Naren and Ashraf, Tajamul and M{\"u}ller, Simon and Schultz, Thomas and Wintergerst, Maximilian WM and Singri, Niharika and Murali, Kaushik and Jain, Mohit},
  booktitle={International Conference on Medical Image Computing and Computer-Assisted Intervention},
  pages={446--455},
  year={2025},
  organization={Springer}
}
